\documentclass{article} 
\usepackage{iclr2027_conference,times}

\usepackage{amsmath,amsfonts,bm}

\def\eqref#1{equation~\ref{#1}}

\def\1{\bm{1}}

\DeclareMathAlphabet{\mathsfit}{\encodingdefault}{\sfdefault}{m}{sl}
\SetMathAlphabet{\mathsfit}{bold}{\encodingdefault}{\sfdefault}{bx}{n}

\usepackage{url}
\usepackage{enumitem}
\usepackage{amsmath}
\usepackage{amssymb}
\usepackage{colortbl}
\usepackage{graphicx}
\usepackage{wrapfig}
\usepackage{needspace}
\usepackage{booktabs}
\usepackage{threeparttable}
\usepackage{tabularx}
\usepackage{algorithm}
\usepackage{algpseudocode}
\usepackage{multirow}
\usepackage{flafter}
\usepackage{hyperref}
\hypersetup{hidelinks}

\title{Beyond Answer Correctness: Executable Derivation Faithfulness for Urban Spatial Reasoning}

\author{Yixuan Wang \quad Pengyang Wang\thanks{Corresponding author.} \\
\parbox[t]{\dimexpr\textwidth-2\tabcolsep\relax}{\raggedright State Key Laboratory of Internet of Things for Smart City and Department of Computer Science, University of Macau (UM) Advanced Research Institute in Hengqin Guangdong-Macao In-Depth Cooperation Zone, University of Macau, Macao SAR} \\
\texttt{yc67882@um.edu.mo} \quad \texttt{pywang@um.edu.mo}
}

\iclrfinalcopy
\begin{document}

\maketitle

\begin{abstract}
Urban spatial reasoning typically relies on external tools to acquire spatial evidence and on multi-step derivations to reach final decisions.
However, answer correctness does not imply derivation faithfulness: models may produce correct answers despite misusing spatial evidence or making errors in intermediate derivations. Outcome-only evaluation and training cannot distinguish these trajectories from faithful ones yielding the same answer.
To address this, we propose UrbanSDF (\underline{\textbf{Urban}} \underline{\textbf{S}}patial \underline{\textbf{D}}erivation \underline{\textbf{F}}aithfulness), a framework for faithful urban spatial reasoning.
UrbanSDF explicitly models how entity bindings determine tool arguments, how returned observations support spatial computations, and how these computations determine final decisions.
To verify these dependencies, we construct executable derivation certificates that assess derivation faithfulness separately from outcome correctness.
The resulting feedback guides a progressive training strategy: after tool-protocol supervision, we address detected errors via targeted process supervision with faithful demonstrations, improving faithful trajectory generation under limited sampling.
Building on this supervision, Conditional-Dual GRPO separates outcome and process feedback during online interaction to favor faithful derivations among answer-correct trajectories.
Across four spatial reasoning tasks, UrbanSDF maintains task accuracy while increasing the proportion of faithful trajectories among correct answers by an average of 31.0\% relatively over the strongest baseline. Our code is available at \url{https://github.com/yiiixuan12/urbansdf_v2}.
\end{abstract}

\begingroup
\setlength{\parskip}{2pt}
\begin{figure}[h]
\centering
\begin{minipage}{\dimexpr\linewidth-2\leftmargini\relax}
\centering
\includegraphics[width=\linewidth,keepaspectratio]{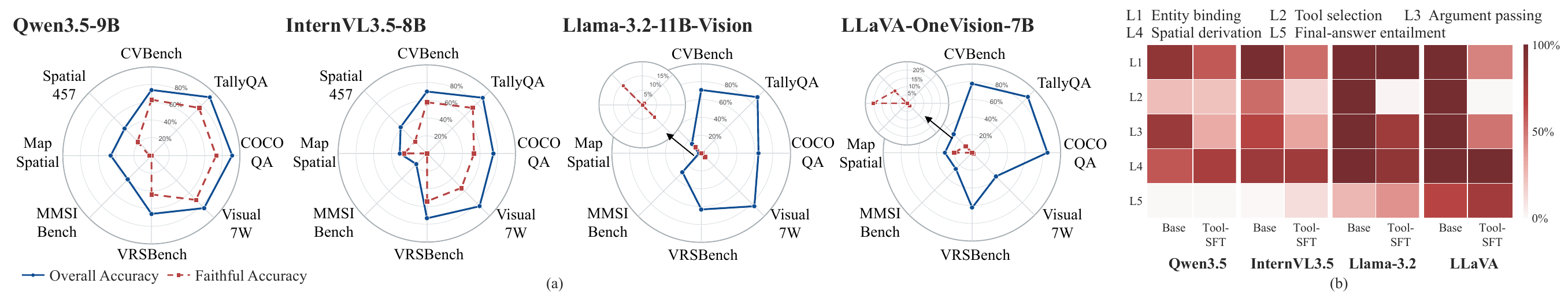}
\setlength{\abovecaptionskip}{-6pt}
\setlength{\belowcaptionskip}{4pt}
\caption{Are VLMs’ spatial reasoning results trustworthy? (a) Answer accuracy and faithful accuracy across four VLMs and eight benchmarks. (b) Layer-wise failure rates in correct-but-unfaithful urban GIS trajectories, locating failures.}
\label{fig1}
\end{minipage}
\end{figure}

\section{Introduction}

Urban spatial reasoning aims to model visual scenes, map structures, and spatial semantics to infer directional, topological, and other spatial relations, supporting complex spatial decisions such as route planning~\citep{feng2025urbanllava}. Models typically query external GIS tools to obtain geographic facts that reasoning models and limited visual inputs alone cannot reliably supply.

However, successfully invoking tools does not imply that a model can faithfully use spatial evidence to derive an answer.
In practice, moving from observations to final decisions typically involves multiple steps of complex spatial derivation, with later steps relying on observations and intermediate results from earlier steps. Breaks in these data dependencies can lead to incorrect entity-coordinate bindings, misuse of spatial reference frames, or even derivations that contradict the actual road network.
More subtly, when the answer space is small, a model may still produce the correct answer despite errors in evidence acquisition or spatial computation. For example, it may miscalculate the length of a route yet still select the shortest one if the ranking among candidate routes remains unchanged.
Figure~\ref{fig1}(a) shows an average gap of 35.4 percentage points between answer accuracy and faithful accuracy across four VLMs on multiple spatial benchmarks~\citep{tong2024cambrian,acharya2019tallyqa,ren2015exploring,zhu2016visual7w,li2024vrsbench,yang2025mmsi,mapspatial2026benchmark,wang2025spatial457}. Further layer-wise analysis of correct-but-unfaithful trajectories reveals frequent errors in stages such as argument passing (L3) and spatial derivation (L4) (Figure~\ref{fig1}(b)), showing that final-answer evaluation overlooks critical derivation errors and fails to reflect true spatial ability.

To mitigate execution errors, existing research primarily adopts workflow constraints and process supervision~\citep{wei2026agenticreasoning}: the former regulates tool calls through predefined pipelines, while the latter provides step-level supervision through process fine-tuning or reinforcement learning. However, compliant workflows or semantically plausible steps do not guarantee that spatial conclusions are faithfully derived from actual tool observations. Ultimately, these methods lack explicit checks on the full spatial data flow: mapping visual entities to query parameters, transferring tool outputs across steps, and geometric and topological derivations supporting final decisions.

This gap not only makes execution faithfulness difficult to verify, but also poses two key challenges to faithful optimization. First, the reward signal is ambiguous: rewards based solely on final answers cannot distinguish faithful from unfaithful correct trajectories, making it difficult to establish a clear preference for faithfulness among answer-correct trajectories. Second, faithful positive trajectories are scarce: complex spatial tasks require multiple data dependencies to hold simultaneously, making faithful rollouts rare under limited sampling and leaving too few positives for online learning.

Building on these considerations, we propose UrbanSDF (\underline{\textbf{Urban}} \underline{\textbf{S}}patial \underline{\textbf{D}}erivation \underline{\textbf{F}}aithfulness), a framework for faithful urban spatial reasoning. It models complex reasoning as a complete execution chain from factual perception to spatial derivation and constructs hierarchical derivation certificates to distinguish faithful from unfaithful execution among answer-correct trajectories. Certificate-identified failures guide targeted process supervision with faithful demonstrations, increasing faithful trajectory generation under limited sampling. We then apply Conditional-Dual GRPO for online optimization, modeling task outcomes and local derivation credit separately to shift policy probability from unfaithful correct trajectories toward faithful ones with intact data dependencies.

Our main contributions are summarized as follows:
\begin{itemize}[leftmargin=*, itemsep=2pt, topsep=2pt, parsep=0pt, partopsep=0pt]
\item We develop a fine-grained faithfulness evaluation mechanism for urban spatial reasoning that decouples answer correctness from derivation faithfulness, providing a quantitative and verifiable basis for identifying unfaithful derivations behind correct answers.
\item We propose UrbanSDF, which uses hierarchical derivation certificates to guide targeted process supervision that alleviates faithful-trajectory scarcity under limited sampling, and conditional dual-track optimization that strengthens faithfulness preferences among answer-correct trajectories, reducing erroneous reinforcement of unfaithful derivations by outcome rewards.
\item Across five cities and four reasoning tasks, UrbanSDF maintains answer accuracy while raising faithful trajectories among correct answers by 31.0\% relatively on average over the best baseline.
\end{itemize}
\endgroup

\section{Related Work}
\noindent\textbf{Urban Spatial Reasoning and Geospatial Agents.}
Existing studies have mainly explored urban spatial understanding and reasoning in multimodal models. UrbanLLaVA~\citep{feng2025urbanllava} integrates urban imagery, geographic information, and trajectory data, while UrbanFeel~\citep{he2026urbanfeel} broadens urban spatial evaluation. However, for specific road networks, precise distances, and complex spatial relations, relying solely on model parameters and visual inputs makes accurate metric and topological judgments difficult. To obtain geographic facts, geospatial agents call external GIS tools for map queries and spatial computations, yet tool calls alone do not guarantee that subsequent derivations faithfully use the returned observations.

\noindent\textbf{Approaches to Faithful Urban Spatial Reasoning.}
Existing methods improve reasoning faithfulness through workflow constraints, evidence consistency, and process-level feedback~\citep{wei2026agenticreasoning}. Spatial-Agent~\citep{bao2026spatialagent} regulates tool use through structured workflows, but valid tool execution does not necessarily ensure the correct use of returned results. CodeV and DeFacto~\citep{hou2026codev,xu2026defacto} improve evidence--answer consistency through tool-related rewards and counterfactual training, respectively. VERITAS~\citep{xu2025veritas} evaluates semantic consistency among reasoning, search actions, retrieved evidence, and final answers in multi-turn retrieval, while Faithful GRPO~\citep{kancheti2026faithful} emphasizes logical consistency and visual evidence grounding in visual spatial reasoning. C-GRPO~\citep{zhang2026chaining} further employs process rewards to guide multi-step reasoning. However, these approaches still do not explicitly verify whether spatial data are correctly propagated across dependent GIS tool calls and faithfully incorporated into downstream spatial computations and final decisions.

\section{Preliminaries}

Given urban visual evidence $\xi$ and a natural-language instruction $q$, the model uses an interaction policy $\pi_\theta$ to call the predefined GIS tool set $\mathcal T$, progressively acquire spatial observations, and generate an explicit derivation $r$ and final answer $y$, where $\theta$ denotes the model parameters.

\noindent\textbf{Tool interaction and execution trajectories.}
At decision step $t$, the model generates an action $\alpha_t$ conditioned on the input $x=(\xi,q)$, tool specifications, and interaction history. The action is either a tool call $a_t=(g_t,p_t)$, where $g_t\in\mathcal T$ and $p_t$ are the selected tool and its arguments, or a terminal submission $\operatorname{Fin}(r,y)$. The environment $\mathcal E$ executes each call and returns an observation $o_t=\mathcal E(a_t)$, which is added to the interaction history. Let $K_\tau$ denote the number of tool calls, and $A_{1:K_\tau}$ and $O_{1:K_\tau}$ the corresponding call and observation sequences. Formally:
\begin{equation}
\label{eq:interaction_trajectory}
\alpha_t\sim\pi_\theta(\cdot\mid x,\mathcal T,h_t),\quad
\tau=\left(A_{1:K_\tau},O_{1:K_\tau},r,y\right)
\sim\mathbb P_{\pi_\theta,\mathcal E}(\cdot\mid x,\mathcal T),
\end{equation}
here, $h_t$ contains prior tool calls $A_{<t}$, observations $O_{<t}$, and retained planning text, while the environment $\mathcal E$ supplies the task-specific geographic region and GIS data.

\noindent\textbf{Trajectory validity, correctness, and faithfulness.}
$V_x(\tau)\in\{0,1\}$ indicates whether a trajectory is valid for answer extraction and faithfulness assessment. For valid trajectories, $C_x(\tau),H_x(\tau)\in\{0,1\}$ denote answer correctness and derivation faithfulness, requiring the derivation to be grounded in input evidence and interaction records and to entail $y$. We define $\mathcal F_x=\{\tau:C_x(\tau)=H_x(\tau)=1\}$ as correct-and-faithful and $\mathcal U_x=\{\tau:C_x(\tau)=1,H_x(\tau)=0\}$ as correct-but-unfaithful.

Our objective is to increase the probability that the model generates correct and faithful trajectories through autonomous tool interaction over the task distribution $x\sim\mathcal D$:
\begin{equation}
\label{eq:faithful_objective}
\theta^\star
\in \operatorname*{arg\,max}_{\theta}
\mathbb E_{x\sim\mathcal D}
\left[
\mathbb P_{\pi_\theta,\mathcal E}
\left(\tau\in\mathcal F_x\mid x,\mathcal T\right)
\right].
\end{equation}

\section{Proposed Method}
\begin{figure}[t]
\centering
\includegraphics[width=\linewidth]{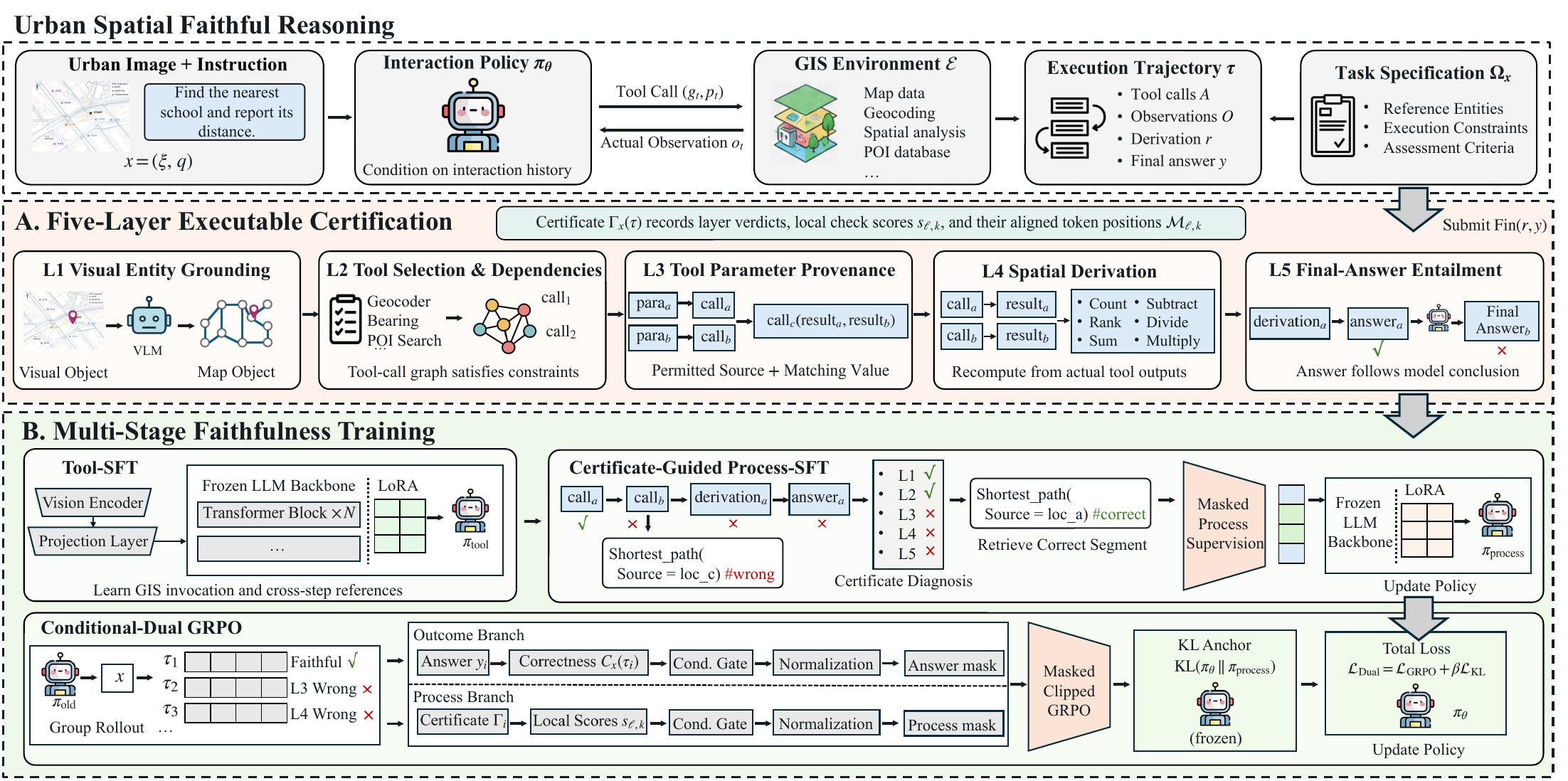}
\caption{Overview of UrbanSDF. Five-layer executable certificates verify GIS interaction trajectories and guide targeted Process-SFT and Conditional-Dual GRPO for faithful spatial reasoning.}
\label{fig:framework}
\end{figure}

As shown in Figure~\ref{fig:framework}, UrbanSDF combines five-layer executable certificates with three progressive training stages: (i) Tool Interaction Supervision, (ii) Certificate-Guided Process Supervision, and (iii) Conditional-Dual GRPO, to improve correct and faithful trajectory generation.

\subsection{Derivation Faithfulness and Executable Certificates}
To characterize spatial data flow, we build a five-layer execution chain and verify each valid trajectory against $\Omega_x$. Let $\mathcal K_\ell(x,\tau;\Omega_x)$ denote the applicable checks at layer $\ell$, with $c_{\ell,k}(\tau)\in\{0,1,\bot\}$ indicating fail, pass, or unresolved; their conjunction gives the layer verdict:
\begin{equation}
\label{eq:layer_checks}
c_\ell(\tau)=\prod_{k\in\mathcal K_\ell}c_{\ell,k}(\tau),
\qquad \ell=1,\ldots,5.
\end{equation}
Omitted required checks are retained and fail when assessable; inapplicable checks are excluded, and empty sets score 1. See Appendix~\ref{app:method_details} for unresolved cases and handling rules.

\noindent\textbf{L1: Visual entity grounding.}
We check whether the model binds the visual objects specified by the instruction to the correct map entities: for role $j$, $\widehat e_{\tau,j}$ is the entity bound by trajectory $\tau$ and $e^\star_{x,j}$ is the task-specified reference, so $c_{1,j}(\tau)=\mathbf 1[\widehat e_{\tau,j}=e^\star_{x,j}]$ for $j\in\mathcal K_1$.

\noindent\textbf{L2: Tool selection and dependencies.}
We construct a dependency graph $\mathcal G_\tau$, with tool calls as nodes and result dependencies as directed edges, and check whether it satisfies the task-specified constraints $\phi_{x,k}$: $c_{2,k}(\tau)=\mathbf 1[\mathcal G_\tau\models\phi_{x,k}]$, $k\in\mathcal K_2$.

\noindent\textbf{L3: Tool parameter provenance.}
For each call, we further check whether parameter sources satisfy the task constraints and whether supplied values match the actual referenced content:
\begin{equation}
\label{eq:parameter_provenance}
c_{3,t}(\tau)=1\quad\Longleftrightarrow\quad \forall j\in\mathcal J_t,\;\left[\sigma_{\tau,t,j}\in\mathcal S_{x,t,j}(\tau)\;\land\;p_{\tau,t,j}^{\mathrm{val}}=p_{\tau,t,j}^{\mathrm{src}}\right],\quad t\in\mathcal K_3,
\end{equation}
here, $t\in\mathcal K_3$ denotes a call position in trajectory $\tau$, and $\mathcal J_t$ its required arguments; $\sigma_{\tau,t,j}$ and $\mathcal S_{x,t,j}(\tau)$ are actual and permitted sources, while $p_{\tau,t,j}^{\mathrm{val}}$ and $p_{\tau,t,j}^{\mathrm{src}}$ are the supplied and referenced values compared by type, aligned across trajectories by key $k$.

\noindent\textbf{L4: Spatial derivation.}
After tool execution, the model integrates tool outputs with prior steps to form spatial conclusions. The verifier recomputes the derived results \(D^{\mathrm{rep}}\) and decisions \(Z^{\mathrm{rep}}\) from actual outputs and compares them with model-reported \(\widehat D\) and \(\widehat Z\):
\begin{equation}
\label{eq:spatial_derivation}
c_{4,k}(\tau)=1
\quad\Longleftrightarrow\quad
\Delta_{x,k}\left(
(\widehat D,\widehat Z),
(D^{\mathrm{rep}},Z^{\mathrm{rep}})
\right)
\leq\delta_{x,k},
\qquad k\in\mathcal K_4,
\end{equation}
here, \(\Delta_{x,k}\) and \(\delta_{x,k}\) denote the discrepancy measure and tolerance for check \(k\); see Appendix~\ref{app:method_details}.

\noindent\textbf{L5: Final-answer entailment.}
We check whether the submitted answer $y$ agrees with $R_x(\widehat Z)$, the answer entailed by the model's conclusion: $c_{5,1}(\tau)=\mathbf 1[y=R_x(\widehat Z)]$. Unlike answer correctness, this check evaluates internal entailment rather than comparing $y$ against the reference answer.

\noindent\textbf{Certificate construction and faithfulness assessment.}
For each resolved check, the verifier records a local score $s_{\ell,k}(\tau)\in[0,1]$ and output span $\mathcal M_{\ell,k}(\tau)$, while unresolved checks are marked $(\bot,\bot,\varnothing)$. Together they form the certificate $\Gamma_x(\tau)$, and overall faithfulness is their conjunction:
\begin{equation}
\label{eq:derivation_certificate}
\Gamma_x(\tau)=\left(
\{c_\ell(\tau)\}_{\ell=1}^{5},
\left\{
\bigl(c_{\ell,k}(\tau),s_{\ell,k}(\tau),\mathcal M_{\ell,k}(\tau)\bigr)
\right\}_{\ell,k}
\right),
\qquad
H_x(\tau)=\prod_{\ell=1}^{5}c_\ell(\tau).
\end{equation}
Detailed verification and scoring rules are provided in Appendix~\ref{app:method_details}.

\subsection{Multi-Stage Faithfulness Training}

To improve correct and faithful trajectory generation during autonomous interaction, we propose a progressive three-stage training framework combining supervision with online optimization.

\noindent\textbf{Tool Interaction Supervision.}
We first use Tool-SFT to supervise tool calls and arguments in demonstrations $\tau^\star$. Let $u_n^\star$, $h_n^\star$, and $m_n$ denote the target token, context, and binary mask, and $\mathcal D_{\mathrm{sup}}$ the training distribution. Minimizing the following loss yields $\pi_{\mathrm{tool}}$:
\begin{equation}
\label{eq:tool_sft}
\mathcal L_{\mathrm{SFT}}(\theta)
=
-\mathbb E_{(x,\tau^\star,m)\sim\mathcal D_{\mathrm{sup}}}
\left[
\frac{\sum_n m_n\log\pi_\theta(u_n^\star\mid h_n^\star)}
{\sum_n m_n}
\right].
\end{equation}
\noindent\textbf{Certificate-Guided Process Supervision.}
After tool training, the model may still make errors in result referencing and derivation computation, making faithful trajectories difficult to sample consistently. Process-SFT applies certificate checks to trajectories $\tau$ generated by $\pi_{\mathrm{tool}}$ and selects the corresponding correct segments for failed checks from a faithful demonstration $\tau^\star\in\mathcal F_x$. Let $\mathcal P_x(\tau,\tau^\star)$ denote the token positions of these segments and define $m_n=\mathbf 1[n\in\mathcal P_x(\tau,\tau^\star)]$; continuing to optimize $\mathcal L_{\mathrm{SFT}}$ under this targeted mask yields $\pi_{\mathrm{process}}$.

\noindent\textbf{Conditional-Dual GRPO.}
To handle autonomous interaction beyond supervision, we initialize from $\pi_{\mathrm{process}}$ and apply Conditional-Dual GRPO (Dual-GRPO), based on GRPO~\citep{shao2024deepseekmath}, to compare answer correctness and local process scores separately.

For each input $x$, the policy $\pi_{\mathrm{old}}$ interacts with $\mathcal E$ to sample $N$ trajectories $G_x=\{\tau_i\}_{i=1}^{N}$. Among valid trajectories $\mathcal V=\{i:V_x(\tau_i)=1\}$, the Outcome branch compares answer correctness $C_x(\tau_i)$, while the Process branch aligns checks by entity role, parameter purpose, and target to compare local scores $s_{\ell,k}(\tau_i)$. A branch updates only with at least two comparable samples and group standard deviation exceeding $\eta$, yielding the Outcome and Process advantages:
\begin{equation}
\label{eq:dual_advantages}
A_i^{\mathrm o}
=
\frac{C_x(\tau_i)-\mu_C}{\sigma_C},
\qquad
A_{i,\ell,k}^{\mathrm p}
=
\frac{s_{\ell,k}(\tau_i)-\mu_{\ell,k}}{\sigma_{\ell,k}},
\qquad i\in\mathcal V,
\end{equation}
here, $\mu$ and $\sigma$ are the mean and population standard deviation over each branch's comparison samples. Token masks localize advantages: $A_i^{\mathrm o}$ to final-answer tokens and $A_{i,\ell,k}^{\mathrm p}$ to certificate positions $\mathcal M_{\ell,k}(\tau_i)$. Let $m_{i,n}^b$ denote the mask, with $N_{i,b}=\sum_n m_{i,n}^b$ covered tokens. Branches with all-positive or all-negative nonzero advantages are excluded; the rest are recentered as $\widetilde A_i^b$. For token $u_{i,n}$, define $\rho_{i,n}(\theta)=\pi_\theta(u_{i,n}\mid h_{i,n})/\pi_{\mathrm{old}}(u_{i,n}\mid h_{i,n})$, with context $h_{i,n}$ and $\pi_{\mathrm{old}}$ fixed per group.

To limit policy drift, we use GRPO clipping with a sampled penalty to frozen $\pi_{\mathrm{process}}$:
\begin{equation}
\label{eq:process_reference_kl}
\begin{aligned}
\mathcal L_{\mathrm{KL}}(\theta;G_x)
&=\mathbb E_i\left[
\frac{1}{T_i}\sum_{n\in\mathcal Q_i}
\bigl(e^{d_{i,n}}-d_{i,n}-1\bigr)\right],
\qquad
d_{i,n}
=\log\frac{\pi_{\mathrm{process}}(u_{i,n}\mid h_{i,n})}
{\pi_\theta(u_{i,n}\mid h_{i,n})}.
\end{aligned}
\end{equation}
Here, $\mathcal Q_i$ contains the retained model-generated positions across stages, $T_i=|\mathcal Q_i|$, and $\mathbb E_i$ averages over valid trajectories used for the update. We normalize each branch loss by its covered tokens, combine the branches, and add the regularizer to obtain the Dual-GRPO objective:
\begin{equation}
\label{eq:conditional_dual_grpo}
\resizebox{0.90\linewidth}{!}{$\displaystyle
\mathcal L_{\mathrm{Dual}}(\theta;G_x)
=-\mathbb E_i\Biggl[
\sum_{b:N_{i,b}>0}
\frac{\lambda_b}{N_{i,b}}
\sum_n m_{i,n}^b\times
\min\!\left(
\rho_{i,n}(\theta)\widetilde A_i^b,\,
\operatorname{clip}\!\left(
\rho_{i,n}(\theta),1-\epsilon,1+\epsilon
\right)\widetilde A_i^b
\right)
\Biggr]
+\beta\,\mathcal L_{\mathrm{KL}}(\theta;G_x),
$}
\end{equation}
here, $\lambda_b$, $\epsilon$, and $\beta$ denote the branch weight, clipping parameter, and regularization strength, respectively. The shared loss combines outcome and local process feedback as a training surrogate for the trajectory-level objective in \eqref{eq:faithful_objective}. Details of supervision construction, semantic check matching, token masks, and Controlled stabilization appear in Appendix~\ref{app:training_details}.

\Needspace{12\baselineskip}
\section{Experiments}

Our experiments address the following six research questions:
\begin{itemize}[leftmargin=*, itemsep=2pt, topsep=2pt]
\item \textbf{RQ1 (Overall Performance):} Can UrbanSDF improve derivation faithfulness while maintaining answer accuracy on spatial reasoning tasks compared with existing baselines?
\item \textbf{RQ2 (Execution Certificate Effectiveness):} Can the proposed execution certificates identify derivation errors behind correct answers across different spatial reasoning benchmarks?
\item \textbf{RQ3 (Component Analysis):} How do certificate verification, tool-protocol alignment, targeted process supervision, and conditional dual-track optimization each contribute to faithful reasoning?
\item \textbf{RQ4 (Faithfulness Optimization Analysis):} Which reasoning bottlenecks limit faithful positive sampling, how does targeted process supervision alleviate them, and how does conditional dual-track optimization strengthen faithfulness among answer-correct trajectories?
\item \textbf{RQ5 (Cross-Backbone Applicability):} Can UrbanSDF consistently improve spatial derivation faithfulness across diverse vision-language model backbones?
\item \textbf{RQ6 (Cross-City Generalization):} Can UrbanSDF trained on seen cities generalize to unseen cities while maintaining answer correctness and derivation faithfulness?
\end{itemize}

\subsection{Experimental Settings}
\label{sec:experimental_settings}

We evaluate the faithfulness of UrbanSDF's reasoning on shared urban spatial reasoning tasks in a common GIS tool environment. Full details of dataset construction, metric definitions, tool interfaces, baseline workflow adaptations, and runtime configurations are provided in Appendix~\ref{app:dataset_configuration}.

\noindent\textbf{Datasets.}
We build a verified pool of roughly 6,000 OpenStreetMap tasks across New York, Sydney, Singapore, Berlin, and Tokyo, covering four multi-hop spatial tasks: comparing multi-segment route distances, assessing route constraints, analyzing road-closure impacts, and determining goal-search directions. Each instance pairs an urban map image, a constraint instruction, and GIS tools returning spatial observations that the model must derive from to select a discrete option.

\noindent\textbf{Baseline Methods.}
\textbf{Geospatial Workflow Methods.} Spatial-Agent~\citep{bao2026spatialagent} and GeoFlow~\citep{bhattaram2025geoflow} use spatial-concept guidance and workflow orchestration, respectively, to regulate GIS tool calls and reduce tool misuse, thereby improving execution reliability and traceability.
\textbf{Evidence-Grounded Reasoning Methods.} CodeV~\citep{hou2026codev} and DeFacto~\citep{xu2026defacto} use tool-related rewards and counterfactual training, respectively, to guide models to answer based on actual observations and reduce unsupported inferences.
\textbf{Process-Based Reinforcement Learning Methods.} C-GRPO~\citep{zhang2026chaining} and Tree-GRPO~\citep{ji2026tree} use citation-aware evidence-chain rewards and tree-structured relative advantages, respectively, to provide training feedback for intermediate decisions and improve the reliability of multi-step reasoning; all baseline workflow adaptations are documented in Appendix~\ref{app:dataset_configuration}.

\noindent\textbf{Evaluation Protocol.}
We partition the task pool into training, development, and test pools at roughly $8{:}1{:}1$, and allocate Tool-SFT, Process-SFT, and GRPO subsets at roughly $5{:}2{:}2$ (stage-balanced counts in Appendix~\ref{app:dataset_configuration}). The development set guides model selection and hyperparameter tuning. To control for visual differences, Controlled supplies correct entity bindings to focus on downstream spatial derivation, whereas Full requires autonomous visual binding and derivation for end-to-end assessment. All methods are scored on the same test set with a unified deterministic evaluator. We report overall accuracy (OA), faithful accuracy (FA), wrong-answer rate (WR), invalid rate (IR; per-method verifier-assessable share $100\%-\mathrm{IR}$ in Appendix~\ref{app:dataset_configuration}), faithful (FC) and unfaithful (CBUFR) proportions among correct trajectories, and CBUF L1--L5 and unconditional layer-wise rates.

\noindent\textbf{Implementation Details.}
We conduct our main experiments with Qwen3.5-9B (Qwen) and evaluate cross-backbone applicability on InternVL3.5-8B (InternVL), Llama-3.2-11B-Vision (Llama), and LLaVA-OneVision-7B (LLaVA). All backbones use LoRA on four RTX 4090 GPUs (24\,GiB), eight trajectories per group, greedy decoding, and post-generation deterministic verification.

\begin{table}[t]
\centering
\begin{threeparttable}
\caption{End-to-end performance and CBUF layer-wise derivation failure rates on Qwen3.5-9B (\%).}
\label{tab:rq1_effectiveness}
\footnotesize
\setlength{\tabcolsep}{3.2pt}
\renewcommand{\arraystretch}{1.08}
\begin{tabularx}{\linewidth}{@{}Xl*{11}{r}@{}}
\toprule
Method & Setting & OA $\uparrow$ & FA $\uparrow$ & FC $\uparrow$ & CBUFR $\downarrow$ & WR $\downarrow$ & IR $\downarrow$ & L1\tnote{*}$\downarrow$ & L2$\downarrow$ & L3$\downarrow$ & L4$\downarrow$ & L5$\downarrow$ \\
\midrule
\multirow{2}{*}{Spatial-Agent} & Controlled & 61.0 & 40.3 & 66.1 & 33.9 & 35.4 & 3.6 & -- & 7.3 & 21.3 & 93.3 & 0.0 \\
 & Full & 48.7 & 16.6 & 34.0 & 66.0 & 50.8 & 0.6 & 58.8 & 9.4 & 30.5 & 54.9 & 0.9 \\
\addlinespace[2pt]
\multirow{2}{*}{GeoFlow} & Controlled & 60.6 & 40.8 & 67.4 & 32.6 & 36.1 & 3.3 & -- & 5.6 & 8.4 & 97.2 & 0.0 \\
 & Full & 32.1 & 4.1 & 12.9 & 87.1 & 62.3 & 5.5 & 58.1 & 78.8 & 89.7 & 51.7 & 0.0 \\
\addlinespace[2pt]
\multirow{2}{*}{CodeV} & Controlled & 70.5 & 55.4 & 78.7 & 21.3 & 29.1 & 0.4 & -- & 0.0 & 1.8 & 98.2 & 0.0 \\
 & Full & 46.2 & 13.1 & 28.4 & 71.6 & 53.1 & 0.7 & 61.7 & 0.8 & 15.0 & 64.6 & 0.4 \\
\addlinespace[2pt]
\multirow{2}{*}{DeFacto} & Controlled & 66.8 & 51.6 & 77.3 & 22.7 & 32.1 & 1.1 & -- & 0.0 & 1.8 & 98.2 & 0.0 \\
 & Full & 47.0 & 12.3 & 26.1 & 73.9 & 52.0 & 1.0 & 61.9 & 0.8 & 15.5 & 67.9 & 0.4 \\
\addlinespace[2pt]
\multirow{2}{*}{C-GRPO} & Controlled & 61.4 & 34.6 & 56.4 & 43.6 & 37.8 & 0.8 & -- & 78.4 & 79.9 & 88.1 & 0.0 \\
 & Full & 51.6 & 16.8 & 32.6 & 67.4 & 47.9 & 0.6 & 65.5 & 7.9 & 17.9 & 61.5 & 0.4 \\
\addlinespace[2pt]
\multirow{2}{*}{Tree-GRPO} & Controlled & 61.2 & 42.5 & 69.4 & 30.6 & 37.0 & 1.8 & -- & 11.0 & 14.0 & 89.7 & 0.0 \\
 & Full & 51.2 & 16.3 & 31.8 & 68.2 & 48.1 & 0.7 & 66.0 & 7.5 & 19.0 & 59.3 & 0.0 \\
\midrule
\rowcolor{gray!18}
 & Controlled & \textbf{93.1} & \textbf{83.6} & \textbf{89.8} & \textbf{10.2} & \textbf{6.9} & \textbf{0.0} & -- & 1.4 & 5.8 & 94.2 & 0.0 \\
\rowcolor{gray!18}
\multirow{-2}{*}{\textbf{UrbanSDF}} & Full & \textbf{66.3} & \textbf{33.4} & \textbf{50.3} & \textbf{49.7} & \textbf{33.7} & \textbf{0.0} & 76.6 & 7.1 & 21.3 & 46.4 & 6.7 \\
\bottomrule
\end{tabularx}
\begin{tablenotes}[flushleft]
\scriptsize
\item[*] L1--L5 rates are over CBUF traces; L1 is omitted in Controlled. Verifier-assessable shares ($100\%-\mathrm{IR}$, 94.5\%--100.0\%) are in Appendix~\ref{app:dataset_configuration}.
\end{tablenotes}
\end{threeparttable}
\end{table}

\Needspace{6\baselineskip}
\subsection{Overall Performance (RQ1)}
\label{sec:rq1_effectiveness}

Table~\ref{tab:rq1_effectiveness} reports end-to-end performance on Qwen3.5-9B. UrbanSDF achieves the highest OA and FA under both Controlled and Full settings, improving FA over the strongest baseline by 28.2 and 16.6 points, respectively, while raising FC by 31.0\% relatively on average with zero invalid outputs ($\mathrm{IR}=0.0\%$). Layer-wise results further expose the gap between compliant tool use and faithful derivation: under Controlled, 98.2\% of CodeV's CBUF trajectories still fail spatial derivation (L4), showing that valid tool calls alone do not ensure correct downstream computation. In contrast, UrbanSDF verifies the full execution chain from entity binding to the final answer so training can localize and correct hidden derivation errors. Thus, UrbanSDF preserves task accuracy while aligning derivations with tool observations; baseline workflow revisions appear in Appendix~\ref{app:dataset_configuration}.

\subsection{Execution Certificate Effectiveness (RQ2)}
\label{sec:rq2_verification}
\begingroup
\setlength{\intextsep}{0pt}
\setlength{\columnsep}{6pt}
\begin{wrapfigure}{r}{0.5\columnwidth}
\centering
\setlength{\abovecaptionskip}{0pt}
\setlength{\belowcaptionskip}{4pt}
\includegraphics[width=\linewidth,trim=0 25bp 0 12bp,clip]{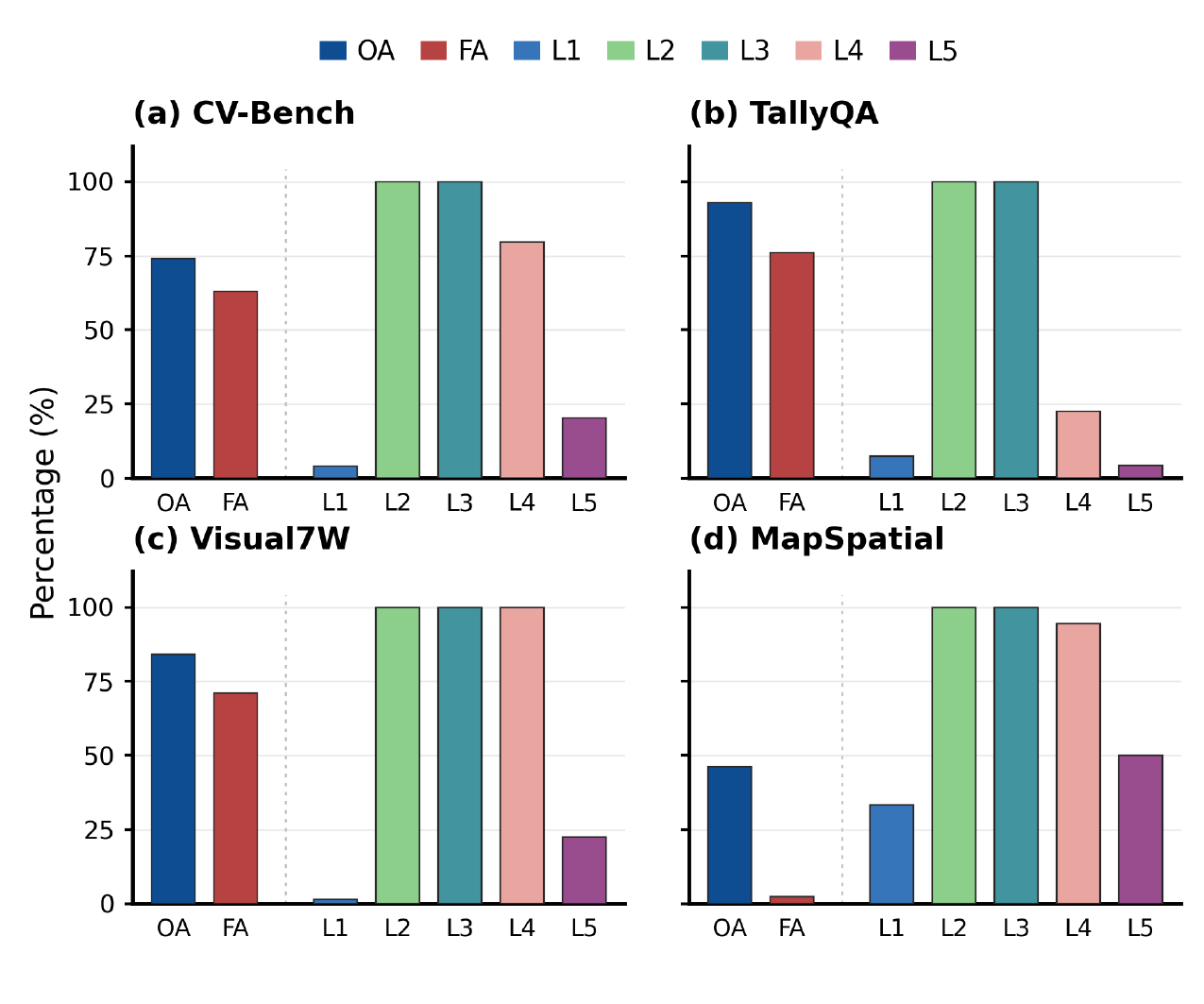}
\caption{Execution-certificate evaluation on different spatial benchmarks (\%).}
\label{fig:rq2_verification}
\smallskip
\end{wrapfigure}

Figure~\ref{fig:rq2_verification} shows Qwen3.5-9B results across four spatial benchmarks, where answer accuracy exceeds faithful accuracy by 21.1 percentage points on average, confirming that many correct answers rely on unfaithful reasoning. On Visual7W, the model must retrieve candidate-box coordinates via tools, compute spatial distances, and map results to options; among its CBUF trajectories, 100.0\% contain spatial derivation errors (L4) and 22.6\% fail final-answer entailment (L5). Similarly, MapSpatial requires identifying map markers and deriving directions, angles, or distances, yet 33.3\% of its CBUF trajectories fail entity binding (L1) and 50.0\% fail entailment (L5). Thus, the five-layer certificate captures genuine reasoning stages across spatial tasks and yields a unified faithfulness metric. Appendix~\ref{app:supplementary_experiments} further verifies robustness to trace transformations and blind human/LLM agreement.
\par
\endgroup

\begin{table}[t!]
\centering
\setlength{\abovecaptionskip}{2pt}
\setlength{\belowcaptionskip}{2pt}
\caption{Component and mechanism ablations of UrbanSDF on Qwen3.5-9B (\%).}
\label{tab:rq3_components}
\footnotesize
\setlength{\tabcolsep}{2.4pt}
\renewcommand{\arraystretch}{1.00}
\begin{tabularx}{\linewidth}{@{}Xcccrrrrrr@{}}
\multicolumn{10}{@{}l}{\textbf{(a) Progressive Training-Stage Ablation (Controlled \& Full)}} \\
\toprule
\multirow{2}{*}{Configuration} & \multirow{2}{*}{Tool-SFT} & \multirow{2}{*}{Process-SFT} & \multirow{2}{*}{Stage-3 RL} & \multicolumn{3}{c}{Controlled} & \multicolumn{3}{c}{Full} \\
\cmidrule(lr){5-7}\cmidrule(l){8-10}
 & & & & OA $\uparrow$ & FA $\uparrow$ & FC $\uparrow$ & OA $\uparrow$ & FA $\uparrow$ & FC $\uparrow$ \\
\midrule
Base & -- & -- & -- & 45.4 & 0.0 & 0.0 & 35.6 & 0.6 & 1.6 \\
Tool-SFT & \checkmark & -- & -- & 60.4 & 43.3 & 71.7 & 51.9 & 11.3 & 21.8 \\
Tool-SFT + Outcome-GRPO & \checkmark & -- & Outcome & 79.2 & 65.9 & 83.3 & 59.3 & 23.4 & 39.5 \\
Tool-SFT + Dual-GRPO & \checkmark & -- & Dual & 77.1 & 67.9 & 88.0 & 60.7 & 29.4 & 48.4 \\
Tool-SFT + Process-SFT & \checkmark & \checkmark & -- & 92.0 & 81.8 & 88.9 & 62.6 & 28.6 & 45.6 \\
Process-SFT + Outcome-GRPO & \checkmark & \checkmark & Outcome & 89.1 & 79.6 & 89.3 & 63.0 & 28.4 & 45.1 \\
\midrule
\rowcolor{gray!18}
\textbf{UrbanSDF} & \checkmark & \checkmark & Dual & \textbf{93.1} & \textbf{83.6} & \textbf{89.8} & \textbf{66.3} & \textbf{33.4} & \textbf{50.3} \\
\bottomrule
\end{tabularx}

\smallskip
\begin{minipage}[t]{0.52\linewidth}
\scriptsize
\setlength{\tabcolsep}{3.5pt}
\renewcommand{\arraystretch}{1.15}
\begin{tabularx}{\linewidth}{@{}Xrrr@{}}
\multicolumn{4}{@{}l}{\textbf{(b) Certificate \& Process Supervision (Full)}} \\
\toprule
Verifier + SFT + RL & OA $\uparrow$ & FA $\uparrow$ & FC $\uparrow$ \\
\midrule
Generic + Full-Traj + Weighted & 58.8 & 21.7 & 36.9 \\
Full Cert. + Full-Traj + Weighted & 60.3 & 25.8 & 42.8 \\
Full Cert. + Targeted + Weighted & 63.9 & 28.5 & 44.6 \\
\midrule
\rowcolor{gray!18}
\textbf{UrbanSDF} & \textbf{66.3} & \textbf{33.4} & \textbf{50.3} \\
\bottomrule
\end{tabularx}
\end{minipage}%
\hfill
\begin{minipage}[t]{0.455\linewidth}
\scriptsize
\setlength{\tabcolsep}{3.5pt}
\renewcommand{\arraystretch}{1.00}
\begin{tabularx}{\linewidth}{@{}Xrrr@{}}
\multicolumn{4}{@{}l}{\textbf{(c) Stage-3 Reward \& Gating (Full)}} \\
\toprule
Policy Optimization Strategy & OA $\uparrow$ & FA $\uparrow$ & FC $\uparrow$ \\
\midrule
Process-SFT & 62.6 & 28.6 & 45.6 \\
+ Outcome-only GRPO & 63.0 & 28.4 & 45.1 \\
+ Weighted-Reward GRPO & 63.9 & 28.5 & 44.6 \\
+ Dual-GRPO w/o Gating & 65.2 & 31.4 & 48.2 \\
\midrule
\rowcolor{gray!18}
\textbf{UrbanSDF} & \textbf{66.3} & \textbf{33.4} & \textbf{50.3} \\
\bottomrule
\end{tabularx}
\end{minipage}

\smallskip
\parbox{\linewidth}{\scriptsize\raggedright All panels use the Qwen3.5-9B test split and deterministic L1--L5 verifier; paired bootstrap confidence intervals appear in Appendix~\ref{app:supplementary_experiments}.}
\end{table}

\Needspace{8\baselineskip}
\subsection{Component Analysis (RQ3)}
\label{sec:rq3_components}

Table~\ref{tab:rq3_components}(a) evaluates the contribution of each training stage under both settings. Starting from the Base model, Tool-SFT establishes basic tool interaction, and adding Outcome-GRPO reaches 65.9\% Controlled FA and 23.4\% Full FA, still trailing the complete method by 17.7 and 10.0 percentage points due to missing cross-step evidence constraints. From the same Tool-SFT initialization, Process-SFT raises Controlled FA from 43.3\% to 81.8\%, whereas directly applying Dual-GRPO reaches only 67.9\%. This is because Process-SFT learns spatial data dependencies directly from corrective demonstrations and increases the sampling probability of faithful trajectories, while online Dual-GRPO relies on within-group process differences that provide limited signal when faithful samples are scarce. Applying Outcome-GRPO after Process-SFT slightly decreases FA under both settings, indicating that answer-only rewards cannot separate faithful derivations from CBUF trajectories; Conditional-Dual GRPO raises UrbanSDF to 83.6\% Controlled and 33.4\% Full FA.

Under the Full setting, Table~\ref{tab:rq3_components}(b) shows consistent gains from certificate granularity and targeted supervision: replacing a generic single-step verifier with the five-layer certificate captures cross-call evidence errors and raises FA by 4.1 points, while targeted Process-SFT focuses updates on failed steps for another 2.7-point gain. Table~\ref{tab:rq3_components}(c) breaks down Stage-3 optimization from the same Process-SFT checkpoint. Merging outcome and process scores into Weighted-Reward GRPO fails to improve FA because a global signal blurs local credit; separating both branches in Dual-GRPO raises FA to 31.4\%, and conditional gating suppresses low-information updates to reach 33.4\% FA and 66.3\% OA. Paired cluster bootstrap confidence intervals are reported in Appendix~\ref{app:supplementary_experiments}.

\subsection{Faithfulness Optimization Analysis (RQ4)}
\label{sec:rq4_faithfulness}
\begingroup
\setlength{\intextsep}{2pt}
\begin{table}[H]
\centering
\newsavebox{\rqFourDiagnosticTable}
\sbox{\rqFourDiagnosticTable}{%
\begin{minipage}[t]{0.55\columnwidth}
\centering
\begin{threeparttable}
\setlength{\abovecaptionskip}{2pt}
\setlength{\belowcaptionskip}{2pt}
\caption{Full-setting faithfulness diagnostics with eight samples per task (\%).}
\label{tab:rq4_faithfulness}
\scriptsize
\fontsize{6.8}{7.8}\selectfont
\setlength{\tabcolsep}{2.2pt}
\renewcommand{\arraystretch}{1.06}
\begin{tabularx}{\linewidth}{@{}Xrrrrrrrr@{}}
\toprule
Stage & FA $\uparrow$ & $U$ & L1 $\downarrow$ & L2 $\downarrow$ & L3 $\downarrow$ & L4 $\downarrow$ & L5 $\downarrow$ & Cov.@8 $\uparrow$ \\
\midrule
Base & 2.7 & 2036 & 74.4 & 32.2 & 72.3 & 42.2 & 0.1 & 10.6 \\
Tool-SFT & 15.1 & 2030 & 64.5 & 1.5 & 13.6 & 63.8 & 0.0 & 24.8 \\
Process-SFT & 32.3 & 1776 & 81.5 & 5.9 & 21.0 & 44.7 & 0.0 & 44.0 \\
\rowcolor{gray!18}
\textbf{UrbanSDF} & \textbf{33.9} & 1801 & 75.1 & 22.4 & 33.7 & 53.9 & 0.0 & \textbf{45.1} \\
\bottomrule
\end{tabularx}
\begin{tablenotes}[flushleft]
\scriptsize
\item[*] Cov.@8 (Coverage@8): percentage of tasks with at least one correct-and-faithful trajectory in eight samples; $U$: CBUF trajectory count.
\end{tablenotes}
\end{threeparttable}
\end{minipage}%
}
\begin{minipage}[t]{0.55\columnwidth}
\raisebox{-\height}{\usebox{\rqFourDiagnosticTable}}
\end{minipage}%
\hfill
\begin{minipage}[t]{0.43\columnwidth}
\centering
\raisebox{-\height}{\includegraphics[width=\linewidth,height=\dimexpr\ht\rqFourDiagnosticTable+\dp\rqFourDiagnosticTable-14pt\relax,keepaspectratio]{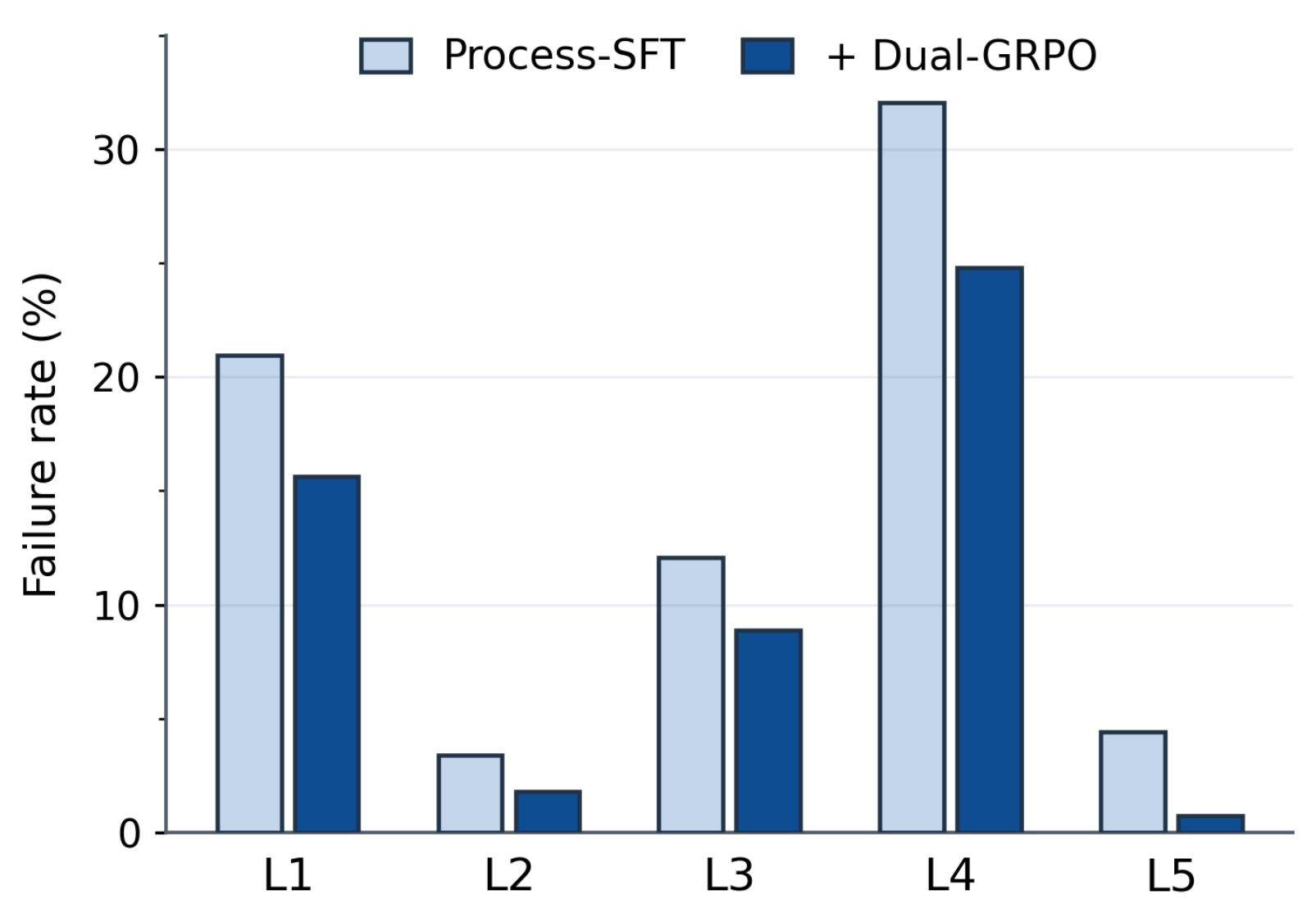}}\par
\makeatletter
\def\@captype{figure}
\let\rqFourMakeCaption\@makecaption
\long\def\@makecaption#1#2{{\scriptsize\rqFourMakeCaption{#1}{#2}}}
\makeatother
\setlength{\abovecaptionskip}{2pt}
\setlength{\belowcaptionskip}{0pt}
\caption{Dual-GRPO effect on layer-wise failure rates (\%).}
\label{fig:rq4_layerwise_failures}
\end{minipage}
\end{table}
\endgroup

To examine the model's ability to generate correct and faithful trajectories after training, we further evaluate the coverage of faithful positives. As shown in Table~\ref{tab:rq4_faithfulness}, after Tool-SFT, the L2 and L3 failure rates among correct-but-unfaithful trajectories decrease, while the spatial derivation (L4) failure rate remains high at 63.8\%. After Process-SFT, FA increases to 32.3\%, and Coverage@8 rises from 24.8\% to 44.0\%, indicating that more tasks can generate at least one correct and faithful trajectory under the same budget of eight samples per task. With Dual-GRPO, FA improves by 5.0\% relatively to 33.9\% and Coverage@8 reaches 45.1\%. Moreover, although the number of $U$ trajectories stays nearly unchanged (1,776 vs.\ 1,801), their share among correct outputs drops by 0.9 percentage points, showing that UrbanSDF improves the faithfulness of correct trajectories.

It is worth noting that the above layer-wise failure rates only reflect the distribution of remaining errors among correct-but-unfaithful trajectories. To assess whether Dual-GRPO reduces errors at each layer, we further recalculate failure rates using all applicable trajectories as the denominator for each layer. Figure~\ref{fig:rq4_layerwise_failures} presents the results for T4 (goal-search direction). As shown, Dual-GRPO reduces failure rates across all five layers (L1--L5), with the largest reduction of 7.23 percentage points in spatial derivation (L4). These findings indicate that Dual-GRPO not only shifts remaining errors across layers but also lowers actual verification failures across all five stages.

\Needspace{14\baselineskip}
\subsection{Cross-Backbone Applicability (RQ5)}
\label{sec:rq5_backbone}
\begingroup
\setlength{\intextsep}{0pt}
\begin{wraptable}{r}{0.5\columnwidth}
\centering
\begin{threeparttable}
\caption{Cross-backbone performance on urban spatial reasoning (\%).}
\label{tab:rq5_backbone}
\scriptsize
\setlength{\tabcolsep}{0.5pt}
\renewcommand{\arraystretch}{1.08}
\begin{tabular*}{\linewidth}{@{\extracolsep{\fill}}llrrrr@{}}
\toprule
\multirow{2}{*}{Backbone} & \multirow{2}{*}{Setting} & \multicolumn{2}{c}{Baseline} & \multicolumn{2}{c}{UrbanSDF} \\
\cmidrule(lr){3-4}\cmidrule(l){5-6}
 & & OA $\uparrow$ & FA $\uparrow$ & OA $\uparrow$ & FA $\uparrow$ \\
\midrule
\multirow{2}{*}{Qwen} & Controlled & 79.2 & 65.9 & \textbf{93.1} & \textbf{83.6} \\
 & Full & 59.3 & 23.4 & \textbf{66.3} & \textbf{33.4} \\
\addlinespace[2pt]
\multirow{2}{*}{InternVL} & Controlled & 72.0 & 19.0 & \textbf{87.4} & \textbf{74.9} \\
 & Full & 57.1 & 13.4 & \textbf{65.7} & \textbf{27.0} \\
\addlinespace[2pt]
\multirow{2}{*}{Llama} & Controlled & 64.6 & 28.1 & \textbf{70.9} & \textbf{47.0} \\
 & Full & 21.0 & 0.0 & \textbf{39.7} & \textbf{6.5} \\
\addlinespace[2pt]
\multirow{2}{*}{LLaVA} & Controlled & 51.3 & 0.0 & \textbf{80.0} & \textbf{34.5} \\
 & Full & 35.6 & 0.0 & \textbf{46.9} & \textbf{3.6} \\
\bottomrule
\end{tabular*}
\begin{tablenotes}[flushleft]
\scriptsize
\item[*] Baseline: Tool-SFT+Outcome-GRPO. 
\end{tablenotes}
\end{threeparttable}
\smallskip
\end{wraptable}

Table~\ref{tab:rq5_backbone} compares UrbanSDF with the outcome-only baseline. UrbanSDF consistently improves both OA and FA across all backbone models. Under the Controlled setting, OA improves by an average of 16.1 percentage points over the baseline, while FA shows a larger average gain of 31.8 percentage points, indicating that UrbanSDF not only improves answer accuracy but also more substantially enhances derivation faithfulness. Notably, under the Full setting, which requires end-to-end reasoning, the baseline OA of Llama and LLaVA is only 21.0\% and 35.6\%, respectively, and their correct outputs still frequently contain entity-grounding errors. Nevertheless, UrbanSDF raises their average FA from 0.0\% to 5.1\%. These results show that UrbanSDF can improve derivation faithfulness even on models with relatively weak baseline performance, further supporting its applicability across different backbones.
\par
\endgroup

\begingroup
\raggedbottom
\setlength{\intextsep}{0pt}
\Needspace{15\baselineskip}
\subsection{Cross-City Generalization (RQ6)}
\begin{wrapfigure}{r}{0.5\columnwidth}
\centering
\setlength{\abovecaptionskip}{1pt}
\setlength{\belowcaptionskip}{4pt}
\includegraphics[width=\linewidth]{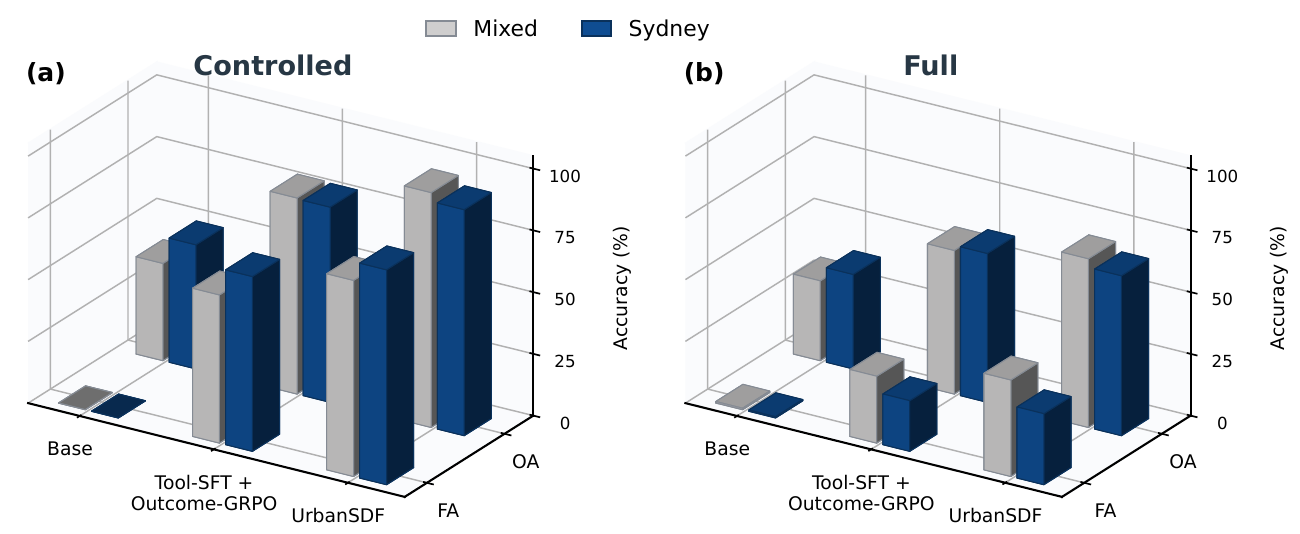}
\caption{Cross-city generalization to Sydney under (a) Controlled and (b) Full settings.}
\label{fig:rq6_city_transfer}
\smallskip
\end{wrapfigure}

Figure~\ref{fig:rq6_city_transfer} reports UrbanSDF's transfer to unseen Sydney using the same Table~\ref{tab:rq1_effectiveness} predictions after training on the other four cities. Under Controlled, OA shifts modestly from 95.1\% on the mixed test set to 91.5\% on Sydney, while FA rises from 79.4\% to 87.0\%. Under Full, OA shifts by 3.5 points from 68.3\% to 64.8\% and FA moves from 39.1\% to 28.8\%, reflecting harder cross-city visual grounding. Moreover, UrbanSDF consistently outperforms the outcome-only baseline on unseen Sydney, improving FA by 16.2 points under Controlled and 8.3 points under Full. These results show that learned tool dependencies and spatial derivation patterns are not tied to city-specific entities or routes, transferring reliably across cities under shared tool interfaces. Moreover, Appendix~\ref{app:supplementary_experiments} shows FA drops by only 2.0 points on average under satellite imagery and road removal.
\par
\endgroup

\Needspace{8\baselineskip}
\section{Conclusion and Future Work}
To address correct-but-unfaithful derivations in urban spatial reasoning, we propose UrbanSDF, which models reasoning as a complete execution chain from entity grounding to final-answer entailment and progressively applies tool supervision, certificate-guided process supervision, and Conditional-Dual GRPO to ground spatial conclusions in actual interaction evidence. Although our evaluation centers on four GIS task families over OSM-rendered maps alongside perturbation tests on satellite imagery and modified road networks, extending executable verification to open-ended tasks and real-world urban scenes raises further grounding challenges from occlusion, dense buildings, and visually similar structures. Future work will extend certificate-guided training to open-domain geospatial workflows and real-world street-view imagery.

\Needspace{8\baselineskip}
\section*{Use of Large Language Models}
Generative AI tools were not used for core research activities, including theoretical framing, mathematical derivations, experimental design, method implementation, data processing, or result interpretation. They were used solely for manuscript language polishing and limited debugging of experimental scripts, never to design or implement the proposed method. All AI-assisted language edits and script modifications were manually reviewed, executed, and verified by the authors to preserve technical accuracy, and the authors take full responsibility for all content, claims, and code.

\Needspace{6\baselineskip}
\section*{Acknowledgments}
This work was supported by The Science and Technology Development Fund, Macao SAR (Project Nos.\ 0001/2026/NRP, 0002/2025/EQP, 0072/2025/AMJ), and the University of Macau (No.\ MYRG-GRG2025-00241-IOTSC).

\bibliographystyle{iclr2027_conference}
\bibliography{iclr2027_conference}

@misc{wei2026agenticreasoning,
  title = {Agentic Reasoning for Large Language Models},
  author = {Wei, Tianxin and Li, Ting-Wei and Liu, Zhining and Ning, Xuying and Yang, Ze and Zou, Jiaru and Zeng, Zhichen and Qiu, Ruizhong and Lin, Xiao and Fu, Dongqi and Li, Zihao and Ai, Mengting and Zhou, Duo and Bao, Wenxuan and Li, Yunzhe and Li, Gaotang and Qian, Cheng and Wang, Yu and Tang, Xiangru and Xiao, Yin and Fang, Liri and Liu, Hui and Tang, Xianfeng and Zhang, Yuji and Wang, Chi and You, Jiaxuan and Ji, Heng and Tong, Hanghang and He, Jingrui},
  year = {2026},
  eprint = {2601.12538},
  archivePrefix = {arXiv},
  primaryClass = {cs.AI},
  url = {https://arxiv.org/abs/2601.12538}
}

@inproceedings{feng2025urbanllava,
  title = {{UrbanLLaVA}: A Multi-modal Large Language Model for Urban Intelligence with Spatial Reasoning and Understanding},
  author = {Feng, Jie and Wang, Shengyuan and Liu, Tianhui and Xi, Yanxin and Li, Yong},
  booktitle = {Proceedings of the IEEE/CVF International Conference on Computer Vision},
  year = {2025}
}

@inproceedings{he2026urbanfeel,
  title = {{UrbanFeel}: A Comprehensive Benchmark for Temporal and Perceptual Understanding of City Scenes through Human Perspective},
  author = {He, Jun and Lin, Yi and Huang, Zilong and Yin, Jiacong and Ye, Junyan and Zhou, Yuchuan and Li, Weijia and Zhang, Xiang},
  booktitle = {The Fourteenth International Conference on Learning Representations},
  year = {2026}
}

@inproceedings{bao2026spatialagent,
  title = {{Spatial-Agent}: Agentic Geo-spatial Reasoning with Scientific Core Concepts},
  author = {Bao, Riyang and Yang, Cheng and Yu, Dazhou and Tang, Zhexiang and Mai, Gengchen and Zhao, Liang},
  booktitle = {Proceedings of the 64th Annual Meeting of the Association for Computational Linguistics (Volume 1: Long Papers)},
  year = {2026},
  pages = {14896--14911},
  publisher = {Association for Computational Linguistics},
  doi = {10.18653/v1/2026.acl-long.679}
}

@inproceedings{bhattaram2025geoflow,
  title = {{GeoFlow}: Agentic Workflow Automation for Geospatial Tasks},
  author = {Bhattaram, Amulya and Chung, Justin and Chung, Stanley and Gupta, Ranit and Ramamoorthy, Janani and Gullapalli, Kartikeya and Marculescu, Diana and Stamoulis, Dimitrios},
  booktitle = {Proceedings of the 33rd ACM International Conference on Advances in Geographic Information Systems},
  year = {2025},
  pages = {1150--1153},
  doi = {10.1145/3748636.3763217}
}

@inproceedings{hou2026codev,
  title = {{CodeV}: Code with Images for Faithful Visual Reasoning via Tool-Aware Policy Optimization},
  author = {Hou, Xinhai and Xu, Shaoyuan and Biyani, Manan and Li, Moyan and Liu, Jia and Hollon, Todd C. and Wang, Bryan},
  booktitle = {Proceedings of the IEEE/CVF Conference on Computer Vision and Pattern Recognition},
  year = {2026},
  pages = {21500--21510}
}

@misc{shao2024deepseekmath,
  title = {{DeepSeekMath}: Pushing the Limits of Mathematical Reasoning in Open Language Models},
  author = {Zhihong Shao and Peiyi Wang and Qihao Zhu and Runxin Xu and Junxiao Song and Xiao Bi and Haowei Zhang and Mingchuan Zhang and Y. K. Li and Y. Wu and Daya Guo},
  year = {2024},
  eprint = {2402.03300},
  archivePrefix = {arXiv},
  primaryClass = {cs.CL},
  url = {https://arxiv.org/abs/2402.03300}
}

@inproceedings{xu2026defacto,
  title = {{DeFacto}: Counterfactual Thinking with Images for Enforcing Evidence-Grounded and Faithful Reasoning},
  author = {Xu, Tianrun and Jing, Haoda and Li, Ye and Wei, Yuquan and Feng, Jun and Chen, Guanyu and Gao, Haichuan and Zhang, Tianren and Liu, Jing and Chen, Feng},
  booktitle = {Forty-third International Conference on Machine Learning},
  year = {2026}
}

@inproceedings{zhang2026chaining,
  title = {Chaining the Evidence: Robust Reinforcement Learning for Deep Search Agents with Citation-Aware Rubric Rewards},
  author = {Zhang, Jiajie and Lv, Xin and Feng, Ling and Hou, Lei and Li, Juanzi},
  booktitle = {Proceedings of the 64th Annual Meeting of the Association for Computational Linguistics (Volume 1: Long Papers)},
  year = {2026},
  pages = {20744--20765},
  publisher = {Association for Computational Linguistics},
  doi = {10.18653/v1/2026.acl-long.950}
}

@inproceedings{ji2026tree,
  title = {Tree Search for {LLM} Agent Reinforcement Learning},
  author = {Ji, Yuxiang and Ma, Ziyu and Wang, Yong and Chen, Guanhua and Chu, Xiangxiang and Wu, Liaoni},
  booktitle = {The Fourteenth International Conference on Learning Representations},
  year = {2026}
}

@inproceedings{tong2024cambrian,
  title = {{Cambrian-1}: A Fully Open, Vision-Centric Exploration of Multimodal {LLMs}},
  author = {Tong, Shengbang and Brown, Ellis and Wu, Penghao and Woo, Sanghyun and Middepogu, Manoj and Akula, Sai Charitha and Yang, Jihan and Yang, Shusheng and Iyer, Adithya and Pan, Xichen and Wang, Ziteng and Fergus, Rob and LeCun, Yann and Xie, Saining},
  booktitle = {Advances in Neural Information Processing Systems},
  volume = {37},
  year = {2024}
}

@inproceedings{acharya2019tallyqa,
  title = {{TallyQA}: Answering Complex Counting Questions},
  author = {Acharya, Manoj and Kafle, Kushal and Kanan, Christopher},
  booktitle = {Proceedings of the AAAI Conference on Artificial Intelligence},
  volume = {33},
  number = {01},
  year = {2019}
}

@inproceedings{ren2015exploring,
  title = {Exploring Models and Data for Image Question Answering},
  author = {Ren, Mengye and Kiros, Ryan and Zemel, Richard},
  booktitle = {Advances in Neural Information Processing Systems},
  volume = {28},
  year = {2015}
}

@inproceedings{zhu2016visual7w,
  title = {{Visual7W}: Grounded Question Answering in Images},
  author = {Zhu, Yuke and Groth, Oliver and Bernstein, Michael and Fei-Fei, Li},
  booktitle = {Proceedings of the IEEE Conference on Computer Vision and Pattern Recognition},
  pages = {4995--5004},
  year = {2016},
  doi = {10.1109/CVPR.2016.540}
}

@inproceedings{li2024vrsbench,
  title = {{VRSBench}: A Versatile Vision-Language Benchmark Dataset for Remote Sensing Image Understanding},
  author = {Li, Xiang and Ding, Jian and Elhoseiny, Mohamed},
  booktitle = {Advances in Neural Information Processing Systems},
  volume = {37},
  pages = {3229--3242},
  year = {2024},
  doi = {10.52202/079017-0106}
}

@article{yang2025mmsi,
  title = {{MMSI-Bench}: A Benchmark for Multi-Image Spatial Intelligence},
  author = {Yang, Sihan and Xu, Runsen and Xie, Yiman and Yang, Sizhe and Li, Mo and Lin, Jingli and Zhu, Chenming and Chen, Xiaochen and Duan, Haodong and Yue, Xiangyu and Lin, Dahua and Wang, Tai and Pang, Jiangmiao},
  journal = {arXiv preprint arXiv:2505.23764},
  year = {2025}
}

@misc{mapspatial2026benchmark,
  title = {Map-based Spatial Reasoning Benchmark},
  author = {{MapSpatial}},
  howpublished = {Hugging Face dataset},
  year = {2026},
  url = {https://huggingface.co/datasets/mapspatial/map-spatial-benchmark}
}

@inproceedings{wang2025spatial457,
  title = {{Spatial457}: A Diagnostic Benchmark for {6D} Spatial Reasoning of Large Multimodal Models},
  author = {Wang, Xingrui and Ma, Wufei and Zhang, Tiezheng and de Melo, Celso M. and Chen, Jieneng and Yuille, Alan},
  booktitle = {Proceedings of the IEEE/CVF Conference on Computer Vision and Pattern Recognition},
  pages = {24669--24679},
  year = {2025},
  doi = {10.1109/CVPR52734.2025.02297}
}

@article{xu2025veritas,
  title = {Beyond Correctness: Rewarding Faithful Reasoning in Retrieval-Augmented Generation},
  author = {Xu, Zhichao and Wu, Zongyu and Zhou, Yun and Feng, Aosong and Zhou, Kang and Woo, Sangmin and Ramnath, Kiran and Tian, Yijun and Qi, Xuan and Qiu, Weikang and Cheong, Lin Lee and Ding, Haibo},
  journal = {arXiv preprint arXiv:2510.13272},
  year = {2025}
}

@article{kancheti2026faithful,
  title = {{Faithful GRPO}: Improving Visual Spatial Reasoning in Multimodal Language Models via Constrained Policy Optimization},
  author = {Kancheti, Sai Srinivas and Kanade, Aditya and Sinha, Rohit and Balasubramanian, Vineeth N. and Ganu, Tanuja},
  journal = {arXiv preprint arXiv:2604.08476},
  year = {2026}
}

\clearpage
\appendix
\raggedbottom
\section*{Appendix}

This appendix presents supplementary experiments and provides details of the method implementation and experimental configurations. Appendix~\ref{app:supplementary_experiments} presents the supplementary experimental settings and analyses; Appendix~\ref{app:method_details} gives the verification and scoring rules for the five-layer derivation certificate; Appendix~\ref{app:training_details} explains how certificates guide supervision-segment selection and online optimization feedback, together with the algorithm; Appendix~\ref{app:dataset_configuration} describes the construction of the four task types, GIS tool interfaces, evaluation metrics, and training and inference configurations.

\section{Supplementary Experiments}
\label{app:supplementary_experiments}

\begin{figure}[H]
\centering
\includegraphics[width=\linewidth]{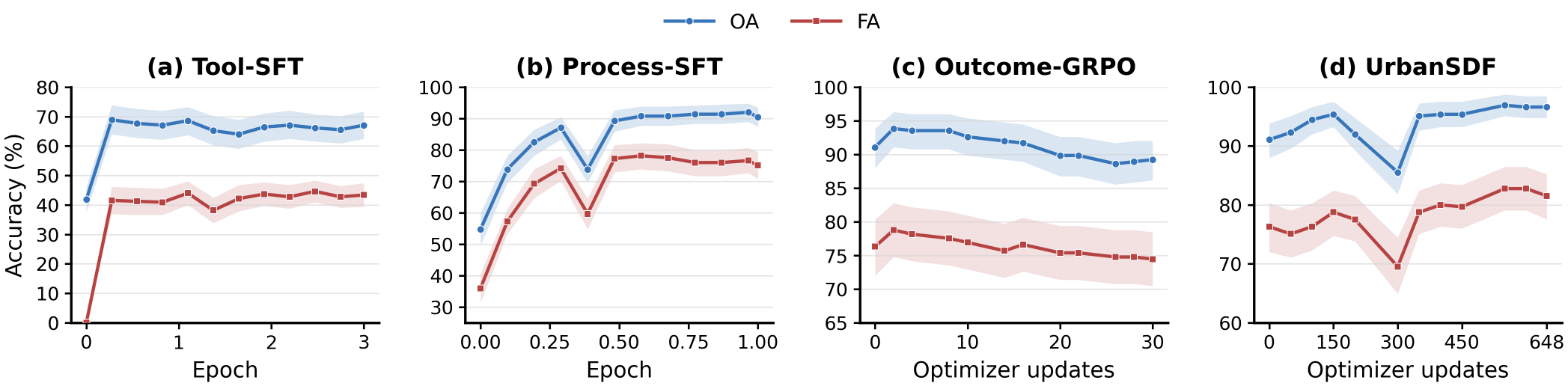}
\caption{Development-set training dynamics of Qwen3.5-9B under Controlled (identical 660-group rollout budget for online RL; effective update counts differ due to branch activation sparsity).}
\label{fig:rq7_training_dynamics}
\end{figure}

\noindent\textbf{Training Dynamics.} Figure~\ref{fig:rq7_training_dynamics} shows how answer accuracy and faithful accuracy evolve on the 165-task development set across training stages under Controlled. Tool-SFT obtains most of its gains early in training before plateauing; introducing Process-SFT further raises FA, indicating that targeted process supervision helps the model learn cross-step data dependencies. During online policy optimization under the same 660-group (5,280-rollout) sampling budget, Outcome-GRPO executes only 30 effective optimizer updates because outcome variance vanishes on most Controlled groups (Table~\ref{tab:app_online_credit}), and its OA and FA rise briefly before declining below initialization. In contrast, UrbanSDF's process checks sustain dense updates across 648 steps; after a mid-training dip, it recovers to improve development OA and FA by 5.7\% and 6.4\% relatively over stage initialization, highlighting the role of certificate feedback in sustaining derivation faithfulness.

\begingroup
\setlength{\intextsep}{0pt}
\begin{wraptable}{r}{0.5\columnwidth}
\centering
\begin{threeparttable}
\caption{Credit activation and localization (\%).}
\label{tab:app_online_credit}
\scriptsize
\setlength{\tabcolsep}{0.5pt}
\renewcommand{\arraystretch}{1.08}
\begin{tabular*}{\linewidth}{@{\extracolsep{\fill}}lrr@{}}
\toprule
Measure & Controlled & Full \\
\midrule
Groups & 659 & 643 \\
Outcome & 37 (5.6) & 240 (37.3) \\
Process & 122 (18.5) & 394 (61.3) \\
Mask & 296 (90.8) & 2064 (100.0) \\
Retained & 279 (85.6) & 1625 (78.7) \\
\bottomrule
\end{tabular*}
\begin{tablenotes}[flushleft]
\scriptsize
\item[*] Groups count rollout groups with at least two valid trajectories (out of 660). Outcome/Process rates are computed over groups; Mask/Retained rates are computed over process checks entering localization. Retained denotes checks with both positive and negative advantages.
\end{tablenotes}
\end{threeparttable}
\smallskip
\end{wraptable}

\noindent\textbf{Online Feedback Availability Analysis.} 
As described above, for multiple trajectories sampled from the same task, the Outcome branch compares answer correctness, while the Process branch compares local check scores for entity binding, parameter passing, and spatial derivation. To examine whether these process-level differences can provide usable feedback during online sampling, we further analyze branch activation and advantage retention in Conditional-Dual GRPO. As shown in Table~\ref{tab:app_online_credit}, the Process branch activates more frequently than the Outcome branch in both settings (Controlled: 18.5\% vs.\ 5.6\%; Full: 61.3\% vs.\ 37.3\%), indicating that local process checks more often provide comparable signals. Among process checks entering token localization, 85.6\% in Controlled and 78.7\% in Full retain both positive and negative advantages after filtering and can therefore contribute to local policy updates. These results show that certificates provide additional online process feedback, most of which preserves effective relative comparison signals after token localization and can participate in training.
\par
\endgroup

\begin{figure}[h]
\centering
\includegraphics[width=\linewidth]{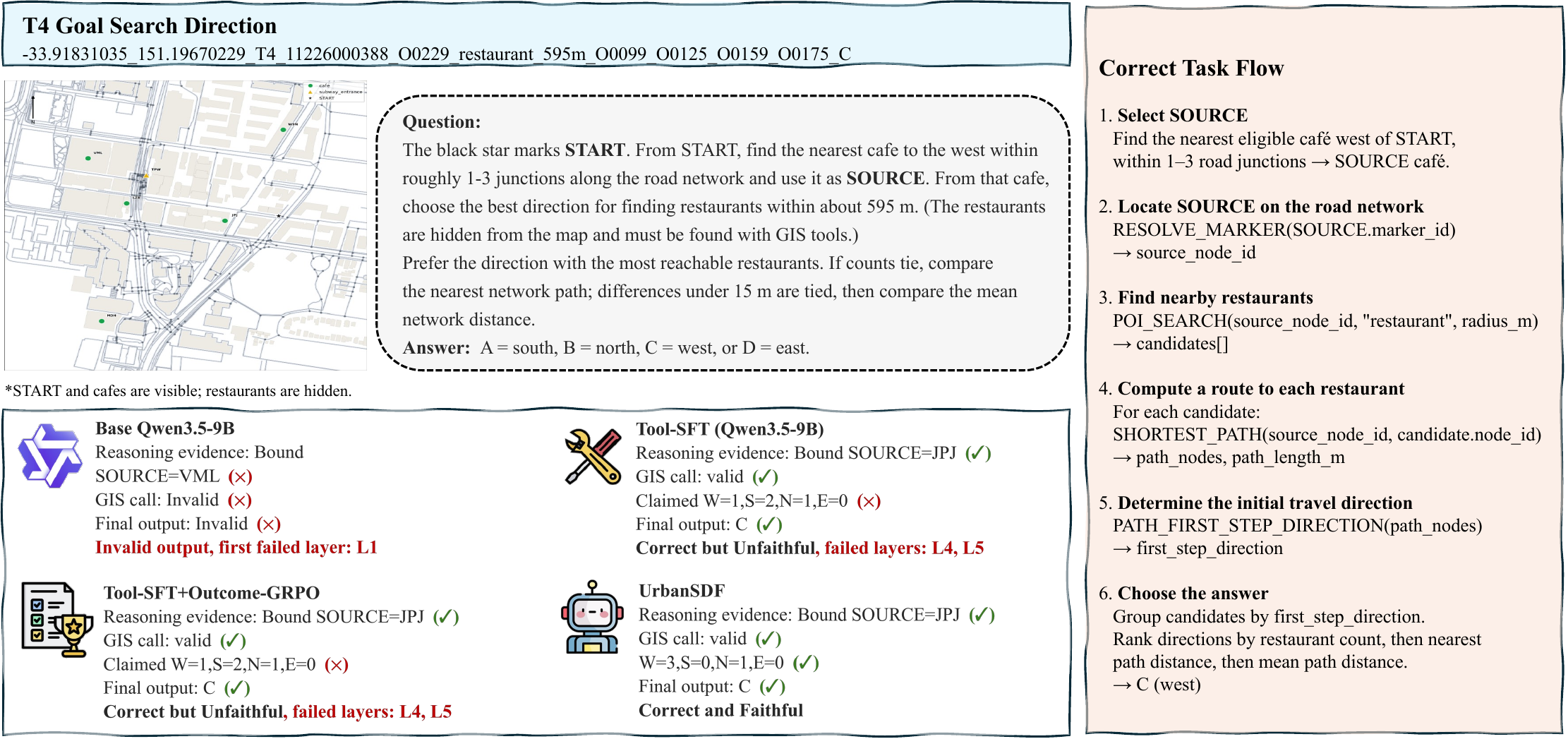}
\caption{Case analysis of the Sydney T4 goal-search task, where the model selects a direction to search for hidden restaurants from a café west of START.}
\label{fig:case-study}
\end{figure}

\noindent\textbf{Case Study.} Figure~\ref{fig:case-study} presents the reasoning processes of different methods on the same goal-search-direction task in Sydney. The task first requires the model to identify the nearest café west of START, approximately 1–3 road junctions away, as the SOURCE. It then resolves the SOURCE on the road network, searches for hidden restaurants, computes shortest paths, and determines the initial travel direction to compare the number of reachable restaurants and their path distances across different directions. The Base model incorrectly binds the SOURCE and fails to make valid tool calls, resulting in an invalid output with L1 as the first failed layer. Tool-SFT and Tool-SFT+Outcome-GRPO both bind the SOURCE correctly and complete valid tool calls, but make spatial derivation errors when aggregating the returned evidence: they claim that there is only one restaurant to the west and two to the south, whereas the tool evidence supports three to the west and none to the south. This occurs because Tool-SFT mainly supervises tool-use behavior, while Outcome-GRPO provides feedback only on the final answer; neither explicitly constrains the faithful derivation from tool observations to spatial conclusions, allowing incorrect intermediate statistics to coexist with a correct final answer. In contrast, UrbanSDF correctly uses the tool evidence to derive the directional statistics and make the final decision, producing a correct and faithful reasoning trajectory.

\begingroup
\setlength{\intextsep}{0pt}
\begin{wraptable}{r}{0.5\columnwidth}
\centering
\begin{threeparttable}
\caption{Certificate acceptance under reasoning trace transformations.}
\label{tab:app_trace_variations}
\scriptsize
\setlength{\tabcolsep}{1.5pt}
\renewcommand{\arraystretch}{1.1}
\begin{tabularx}{\linewidth}{@{}>{\raggedright\arraybackslash}Xrrr@{}}
\toprule
\shortstack[l]{Transformation\\Type} & \shortstack[c]{Number of\\Traces} & \shortstack[c]{Accepted\\Traces} & \shortstack[c]{Acceptance\\Rate} \\
\midrule
Tool-call Reordering & 100 & 100 & 100\% \\
Equivalent Computation & 100 & 100 & 100\% \\
Parameter Reference Substitution & 100 & 75 & 75\% \\
\bottomrule
\end{tabularx}
\end{threeparttable}
\smallskip
\end{wraptable}

\noindent\textbf{Robustness to Reasoning Trace Variations.} To assess whether execution certificates depend on fixed reference traces, we keep the task specifications and verifier unchanged and select 25 instances from each of four GIS task categories in the test set, totaling 100 tasks. We apply three transformations: tool-call reordering, which rearranges independent tool calls; equivalent computation, which changes calculation order or uses mathematically equivalent expressions; and parameter reference substitution, which replaces tool-output field references with corresponding node IDs to test evidence provenance. These transformations target L2, L4, and L3, respectively, yielding 300 traces.

Table~\ref{tab:app_trace_variations} shows that both tool-call reordering and equivalent computation achieve 100\% acceptance rates, indicating that the certificates do not depend on fixed execution orders or computational expressions. For parameter reference substitution, all 75 traces with valid preceding evidence are accepted, while the remaining 25 are rejected because their referenced node IDs lack support from prior tool observations. These findings demonstrate that the certificates accept valid alternative reasoning traces while preserving evidence provenance constraints.

\Needspace{9\baselineskip}
\begin{wraptable}{r}{0.5\columnwidth}
\centering
\begin{threeparttable}
\caption{Performance comparison of Tool-SFT and few-shot prompting.}
\label{tab:tool_sft_fewshot}
\scriptsize
\setlength{\tabcolsep}{1.5pt}
\renewcommand{\arraystretch}{1.1}
\begin{tabular*}{\linewidth}{@{\extracolsep{\fill}}lrrr@{}}
\toprule
Method & OA (\%) $\uparrow$ & FA (\%) $\uparrow$ & FC (\%) $\uparrow$ \\
\midrule
Base Zero-shot & 32.0 & 0.0 & 0.0 \\
Base 2-shot & 49.0 & 1.0 & 2.0 \\
Tool-SFT & 49.0 & 11.0 & 22.4 \\
\bottomrule
\end{tabular*}
\end{threeparttable}
\smallskip
\end{wraptable}

\noindent\textbf{Effectiveness of Tool-SFT in Faithful Reasoning.} Table~\ref{tab:tool_sft_fewshot} compares Tool-SFT with few-shot tool-use prompting on 100 test instances using Qwen3.5-9B under the Full setting. The results show that 2-shot prompting improves OA by 17.0 percentage points, but FA remains at only 1.0\%, indicating limited gains in reasoning faithfulness. In contrast, Tool-SFT improves FA by 10.0 percentage points and FC by 20.4 percentage points at the same OA. Further analysis reveals that although tool specifications and few-shot examples can guide tool use, they do not ensure the correct propagation and use of spatial evidence across steps. None of the 32 correctly answered Base Zero-shot tasks pass the full certificate, while only 1 of the 49 correctly answered 2-shot tasks passes. For example, in a road-closure impact assessment task, the tool returns identical pre- and post-closure route distances of 551.826 m, implying zero distance change. However, the Base model incorrectly classifies the route as unreachable while still selecting the correct final answer, No Impact. Moreover, both Base settings achieve 100\% output parsing success, confirming that the low FA reflects deficiencies in multi-step spatial evidence utilization and reasoning rather than parsing failures.

\Needspace{11\baselineskip}
\begin{wraptable}{r}{0.5\columnwidth}
\centering
\begin{threeparttable}
\caption{Performance changes under tool protocol perturbations across training stages (\%).}
\label{tab:tool_protocol_variations}
\scriptsize
\setlength{\tabcolsep}{1.5pt}
\renewcommand{\arraystretch}{1.1}
\begin{tabular*}{\linewidth}{@{\extracolsep{\fill}}l*{6}{r}@{}}
\toprule
Method & \shortstack{Original\\OA} & \shortstack{Perturbed\\OA} & \shortstack{Original\\FA} & \shortstack{Perturbed\\FA} & \shortstack{Human\\FA} & \shortstack{LLM\\Judge\\FA} \\
\midrule
Tool-SFT & 49.0 & 43.0 & 11.0 & 8.0 & 5.0 & 6.0 \\
Process-SFT & 57.0 & 48.0 & 25.0 & 19.0 & 16.0 & 18.0 \\
UrbanSDF & 60.0 & 54.0 & 32.0 & 28.0 & 27.0 & 26.0 \\
\bottomrule
\end{tabular*}
\end{threeparttable}
\smallskip
\end{wraptable}

\noindent\textbf{Generalization to Tool Protocol Variations.} This section further evaluates UrbanSDF's robustness to tool protocol variations. Using Qwen3.5-9B under the Full setting, we re-evaluate Tool-SFT, Process-SFT, and UrbanSDF on the same 100-task stratified test subset after modifying tool descriptions, parameter aliases, and evidence representations while keeping task content, GIS data, and reference answers unchanged. The resulting traces are then independently and blindly assessed by human experts and an LLM judge, with cross-checking based on the original model reasoning and actual GIS execution logs, without access to automated certificate judgments. This evaluation examines whether UrbanSDF's faithfulness advantage depends on fixed tool protocols or certificate scoring rules.

Table~\ref{tab:tool_protocol_variations} shows that protocol perturbations reduce FA across all three methods, with Process-SFT experiencing the largest decline. This is because Process-SFT primarily learns tool-call patterns and evidence representations from fixed demonstrations, limiting its ability to adapt to unseen protocol variations. In contrast, UrbanSDF's FA decreases by only 4.0 percentage points, indicating its ability to maintain faithful spatial reasoning under protocol changes. Independent blind reviews by human experts and an LLM judge further show that UrbanSDF achieves an average FA of 26.5\% across both blind reviews, outperforming Process-SFT and Tool-SFT by 9.5 and 21.0 percentage points, respectively. These findings further demonstrate that UrbanSDF maintains a robust advantage in reasoning faithfulness under tool protocol variations.
\par
\endgroup

\begin{figure}[h]
\centering
\includegraphics[width=\linewidth]{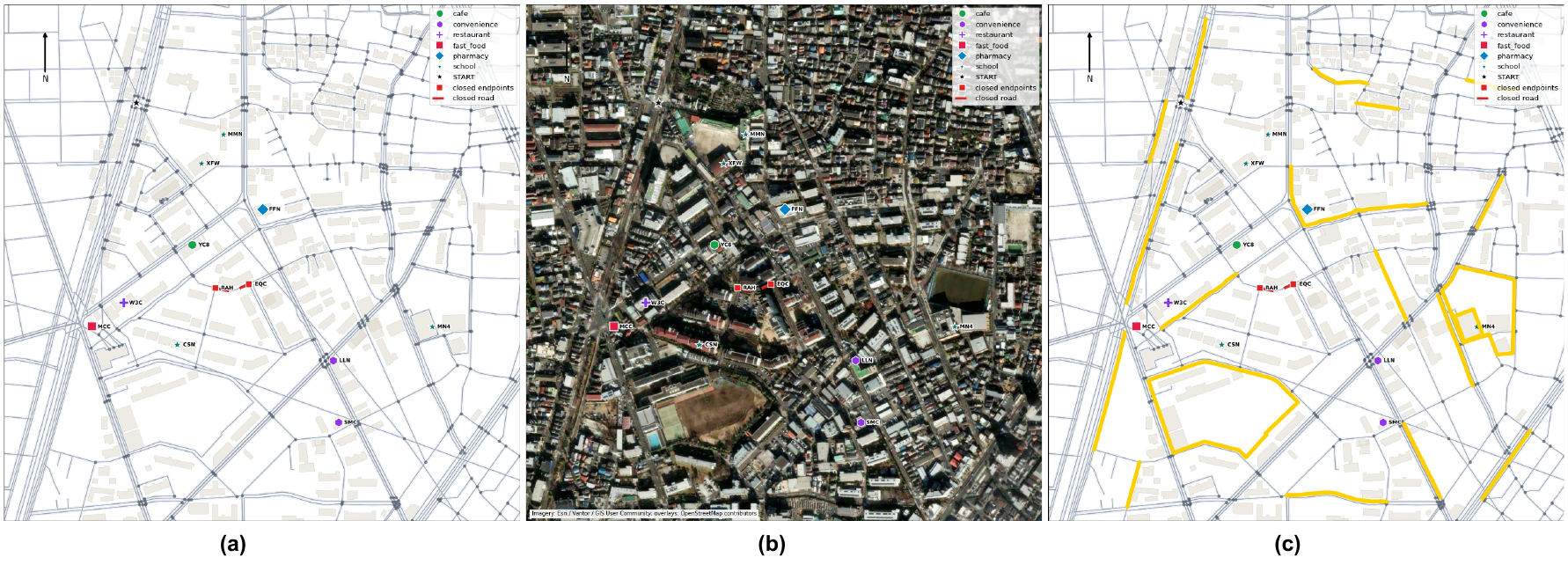}
\caption{Illustration of controlled perturbations: (a) original OSM-rendered map; (b) map appearance variation, replacing the original basemap with Esri World Imagery; (c) road topology variation, removing 20 bidirectional road segments totaling approximately 4.05 km.}
\label{fig:map-pertuation}
\end{figure}

\begingroup
\setlength{\intextsep}{0pt}
\Needspace{11\baselineskip}
\begin{wraptable}{r}{0.5\columnwidth}
\centering
\begin{threeparttable}
\caption{Faithful accuracy under map appearance and road topology perturbations (\%).}
\label{tab:app_map_topology_variations}
\scriptsize
\setlength{\tabcolsep}{1.5pt}
\renewcommand{\arraystretch}{1.1}
\begin{tabularx}{\linewidth}{@{}>{\raggedright\arraybackslash}Xlrrr@{}}
\toprule
Perturbation & Method & \shortstack{Original\\FA} & \shortstack{Perturbed\\FA} & \shortstack{$\Delta$FA\\(pp)} \\
\midrule
\multirow{2}{*}{\shortstack[l]{Map\\Style}} & Process-SFT & 25.0 & 22.0 & $-3.0$ \\
 & UrbanSDF & 32.0 & 30.0 & $-2.0$ \\
\addlinespace[2pt]
\multirow{2}{*}{\shortstack[l]{Road\\Topology}} & Process-SFT & 25.0 & 24.0 & $-1.0$ \\
 & UrbanSDF & 32.0 & 30.0 & $-2.0$ \\
\bottomrule
\end{tabularx}
\end{threeparttable}
\smallskip
\end{wraptable}

\noindent\textbf{Robustness to Map Appearance and Road Topology Variations.}
To further evaluate UrbanSDF's robustness to map visual representations and road network changes, we use the same 100-task test subset and conduct two controlled perturbation experiments. (1) Map Style Perturbation: We replace the original OSM-rendered maps with real satellite imagery from Esri World Imagery while preserving geographic alignment, task markers, and the GIS tool environment to assess adaptation to different visual representations. (2) Road Topology Perturbation: We randomly remove 20 bidirectional road segments, totaling approximately 4.05 km, from the original road network and re-execute GIS operations on the modified network to evaluate adaptation to changes in road connectivity. Figure~\ref{fig:map-pertuation} illustrates the maps and road networks before and after both perturbations. Table~\ref{tab:app_map_topology_variations} reports the corresponding faithful accuracy.

The results show that UrbanSDF's FA decreases by an average of only 2.0 percentage points across both perturbations, demonstrating good robustness. This is because UrbanSDF primarily relies on actual GIS observations and cross-step evidence dependencies for spatial reasoning, rather than fixed map appearances or route results. Under map style changes, visual differences may affect entity grounding, but once the target entities are correctly identified, subsequent GIS queries and spatial computations can still rely on the same geographic information. Under road topology changes, GIS tools return updated routes and distances based on the modified network, allowing the model to reconstruct evidence dependencies for subsequent computations and decisions without relying on the original routes.

\Needspace{14\baselineskip}
\begin{wraptable}{r}{0.5\columnwidth}
\centering
\begin{threeparttable}
\caption{Agreement between automated verification and independent blind review.}
\label{tab:app_verifier_reliability}
\scriptsize
\setlength{\tabcolsep}{1.5pt}
\renewcommand{\arraystretch}{1.1}
\begin{tabularx}{\linewidth}{@{}>{\raggedright\arraybackslash}Xrrr@{}}
\toprule
\shortstack[l]{Verification\\Item} & \shortstack[c]{Compared\\Traces} & \shortstack[c]{Matching\\Judgments} & \shortstack[c]{Agreement\\(\%)} \\
\midrule
Answer Correctness & 98 & 92 & 93.9 \\
L1 Entity Grounding & 81 & 76 & 93.8 \\
L2 Tool Dependencies & 97 & 88 & 90.7 \\
L3 Parameter Provenance & 93 & 82 & 88.2 \\
L4 Spatial Derivation & 62 & 57 & 91.9 \\
L5 Answer Entailment & 75 & 70 & 93.3 \\
\bottomrule
\end{tabularx}
\end{threeparttable}
\smallskip
\end{wraptable}

\noindent\textbf{Verifier Reliability Assessment.}
To assess the reliability of automated five-layer certificate verification, we randomly sample 25 real model traces from each of the four GIS tasks, totaling 100 traces, for independent blind review by human experts and an LLM judge. Model identities and automated certificate results are concealed. Reviewers assess answer correctness and compliance with each certificate layer based solely on task images, original model reasoning traces, and tool execution logs replayed in the original GIS environment. We then cross-check human and LLM judgments and compare them with automated certificate results at each layer. Agreement rates are calculated only for traces where the layer is applicable and both reviewers provide definitive judgments; lower comparison counts (e.g., 62 for L4) occur because upstream invalid outputs or omitted tool calls render downstream layers inapplicable, or because a reviewer declined a definitive judgment. Table~\ref{tab:app_verifier_reliability} summarizes the agreement results.

The results show 93.9\% agreement on answer correctness and 88.2\%--93.8\% agreement across the five certificate layers, with four layers exceeding 90.0\%. These findings indicate high consistency between automated certificate verification and independent blind reviews on most assessable samples, providing evidence for the reliability of automated evaluation of answer correctness and reasoning faithfulness.

\Needspace{12\baselineskip}
\begin{wraptable}{r}{0.5\columnwidth}
\centering
\begin{threeparttable}
\caption{Paired bootstrap confidence intervals for UrbanSDF under the Full setting.}
\label{tab:app_bootstrap_ci}
\scriptsize
\setlength{\tabcolsep}{1.5pt}
\renewcommand{\arraystretch}{1.1}
\begin{tabular*}{\linewidth}{@{\extracolsep{\fill}}lrrr@{}}
\toprule
Metric & \shortstack[c]{Process-SFT\\(\%)} & \shortstack[c]{UrbanSDF\\(95\% CI, \%)} & \shortstack[c]{Improvement\\(95\% CI, pp)} \\
\midrule
OA & 62.6 & 66.3 [62.4, 70.3] & +3.7 [1.1, 6.5] \\
FA & 28.6 & 33.4 [29.0, 38.1] & +4.8 [2.6, 7.1] \\
FC & 45.6 & 50.3 [45.2, 55.6] & +4.7 [1.5, 7.7] \\
\bottomrule
\end{tabular*}
\end{threeparttable}
\smallskip
\end{wraptable}

\noindent\textbf{Bootstrap Confidence Interval Analysis.}
To assess the statistical reliability of our results, we perform 5,000 paired bootstrap resamples over all 725 test tasks under the Full setting. Specifically, we use 244 map regions as sampling clusters, stratified by city, and resample all tasks within each region together to account for spatial correlations. Process-SFT and UrbanSDF share the same resampling indices. For each resample, we recompute OA, FA, FC, and the performance differences between the two methods to obtain 95\% confidence intervals. Table~\ref{tab:app_bootstrap_ci} reports the confidence intervals. The results show that the 95\% confidence intervals for all three performance improvements exclude zero. In particular, UrbanSDF improves FA by 4.8 percentage points, with a confidence interval of [2.6, 7.1]. These findings indicate that the improvements remain statistically supported after accounting for spatial correlations among test instances, providing further evidence for the reliability of UrbanSDF's faithfulness gains.
\par
\endgroup

\section{Verification Rules for Five-Layer Derivation Certificates}
\label{app:method_details}
\noindent\textbf{Trace Parsing and Answer Matching.}
Model-generated trajectories are parsed using deterministic JSON extraction, regular expressions, and predefined alias mappings, without an additional LLM judge. Entity bindings, tool calls, arguments, intermediate computations, and final answers are extracted from the raw outputs, while tool inputs and observations are obtained from actual GIS execution logs. For answer correctness, the final prediction is normalized to a task-defined option ID and compared with the reference label using exact matching. This correctness check is independent of L5, which verifies whether the final answer is supported by the model's own derived conclusion.

L1--L5 all follow the task specification $\Omega_x$. L1 checks entity bindings by canonical ID, using task-defined equivalence mappings or valid sets when needed. L2 matches calls to required operations by purpose and verifies dependencies from returned-result references; missing operations fail, while alternative orders or tools are accepted only when permitted. L3 verifies that each argument comes from an allowed instruction field, binding, or prior tool result and matches its value by type. Numerical equality alone does not establish provenance, and binding errors are not counted again as argument-passing errors.

L4 independently recomputes spatial results and dependent intermediate quantities from actual tool outputs under the task-specified scope and spatial conventions. For $\Delta_{x,k}$, numeric fields use absolute error in the specified units; identifiers and discrete decisions use exact matching, while sets and ordered sequences follow task-specified membership and order predicates. A composite result passes only if all required fields pass. L5 compares the final answer with the option entailed by the model's own conclusion rather than the reference label. For numerical checks, $\varepsilon_{x,k}(\tau)$ denotes absolute error; $\delta_{x,k}$ determines the verdict, while $\delta^{\mathrm s}_{x,k}>0$ is used for graded L4 scores:
\begin{equation}
\label{eq:app_numeric_scores}
s_{4,k}(\tau)=
\begin{cases}
1, & \varepsilon_{x,k}(\tau)\leq\delta^{\mathrm s}_{x,k},\\
\delta^{\mathrm s}_{x,k}/\varepsilon_{x,k}(\tau), & \varepsilon_{x,k}(\tau)>\delta^{\mathrm s}_{x,k}
\end{cases}.
\end{equation}
Each applicable verification check produces one of three verdicts: Pass, Fail, or Unresolved. Pass indicates that the verification requirement is satisfied, while Fail indicates a confirmed violation, including missing required operations or values when their omission can be verified from the execution records. Unresolved (Insufficient Evidence) indicates that necessary evidence, such as prior tool observations, parameter provenance, or intermediate derivations, is unavailable or ambiguous, preventing a definitive judgment. Inapplicable checks are excluded from evaluation.

For numerical checks, distance tolerances are 0.5\,m in T1, T2, and T4, and 1\,m in T3 for verification verdicts, with 0.5\,m used for graded scores across all tasks. Missing, unparsable, or non-finite values receive zero local scores when the corresponding checks are assessable, while discrete checks use binary scores. Local scores do not override verification verdicts.

At the layer level, any confirmed failure yields $c_\ell=0$, all applicable checks passing yields $c_\ell=1$, and otherwise $c_\ell=\bot$. A trajectory is assessable ($V_x=1$) only when all five layer verdicts are resolved, allowing $H_x$ to be computed. If any layer remains unresolved, the trajectory is marked unassessable ($V_x=0$) and counted as $I$ rather than a confirmed derivation failure. A trajectory is classified as correct and faithful ($F$) only when its final answer is correct and all five layers pass.

\section{Certificate-Guided Training Details}
\label{app:training_details}
Algorithm~\ref{alg:certificate_guided_training} presents the complete three-stage training sequence: Tool-SFT, certificate-guided Process-SFT, and online optimization. Let $\pi_{\mathrm{base}}$ be the pretrained backbone policy, $\mathcal D_{\mathrm{tool}}$ the tool-call demonstrations, $\mathcal D_{\mathrm{base}}$ the reference records retained for Process-SFT, $\mathcal D_{\mathrm{train}}$ the task, specification, and faithful-demonstration triples $(x,\Omega_x,\tau_x^\star)$, and $\mathcal B_{\mathrm p}$ the matched process-check branches returned by $\operatorname{Match}$. Supervision masks cover selected assistant-output tokens in their original interaction contexts, excluding prompts and tool responses; each record loss is normalized by its number of supervised tokens.

\noindent\textbf{Supervision-span selection.}
For each assessable failed check, $\operatorname{Select}$ maps its semantic identifier to the corresponding assistant-output span in a faithful demonstration of the same task. The union of located spans forms the token mask; prompts and tool returns remain context only, and an empty mask produces no additional local-supervision record.

During online optimization, assessable required omissions retain failure scores, while resolved checks without localized tokens still contribute to within-group advantage statistics but receive no direct gradient. Let $w_{\mathrm o}$ and $w_{\mathrm p}$ be the Outcome- and Process-track weights, and $w_\ell$ the weight of layer $\ell$; the branch weights are $\lambda_{\mathrm o}=w_{\mathrm o}$ and $\lambda_{(\ell,k)}=w_{\mathrm p}w_\ell$. Check losses are accumulated without normalization by the number of checks. The reference penalty applies only to generated output tokens, excluding prompts and tool responses, with each token counted once. Each eligible sampling group takes one optimizer step before policy resynchronization; because rollout behavior probabilities may differ from those recomputed during training, clipping can activate on the first update.

\noindent\textbf{Cross-trajectory matching.}
$\operatorname{Match}$ aligns checks by semantic unit identifiers (layer and normalized field key), rather than call order. For each identifier observed in at least one valid trajectory, it constructs a score vector over all valid trajectories, filling an absent entry with zero. This zero is used for group comparison, not as a verifier failure verdict. A branch contributes to the token-level loss only when its score standard deviation exceeds $\eta$ and its localized token mask is nonempty.

\noindent\textbf{Controlled auxiliary updates.}
For the Qwen Controlled setting, we introduce two auxiliary updates for cases where the main Dual-GRPO signal is unavailable or insufficient. $\operatorname{NumericUpdate}$ handles isolated numerical errors: when L1--L3 and L5 pass and only one verifiable L4 numeric error remains, it supervises the corrected value with masked cross-entropy (weight 0.25), together with a correct same-field canary when available, using a separate optimizer at 0.1 times the main learning rate. $\operatorname{AnchorUpdate}$ is used when the Dual gate is inactive and all rollouts are faithful, selecting at most two rollouts to preserve correct behavior. Both auxiliary paths retain the applicable preservation loss and reference penalty, whose base coefficient is 0.05 and is multiplied by four for faithful rollouts. $\mathcal L_{\mathrm{pres}}$ assigns (reference-penalty, token-NLL) weights of $(1,0.1)$ to correct selector/lineage spans, $(0.5,0.05)$ to correct answer spans, and $(2,0)$ to correct continuous numeric spans, with empty masks contributing zero. The Dual update follows \eqref{eq:conditional_dual_grpo} with the additional $\mathcal L_{\mathrm{pres}}$, whereas $\operatorname{NumericUpdate}$ and $\operatorname{AnchorUpdate}$ are applied as separate update paths; each admitted group takes one optimizer step.

\begin{algorithm}[H]
\caption{Complete UrbanSDF Training Procedure}
\label{alg:certificate_guided_training}
\scriptsize
\algrenewcommand{\algorithmicrequire}{\textbf{Input:}}
\algrenewcommand{\algorithmicensure}{\textbf{Output:}}
\begin{algorithmic}[1]
\Require $\pi_{\mathrm{base}}$, $\mathcal D_{\mathrm{tool}}$, $\mathcal D_{\mathrm{base}}$, $\mathcal D_{\mathrm{train}}$
\Statex \hspace{\algorithmicindent}$\mathcal T$, $\mathcal E$, $N$, $\eta$, training budgets
\Ensure $\pi_\theta$
\State \textbf{Stage 1: Tool-SFT}
\State Mask tool-call and argument tokens in $\mathcal D_{\mathrm{tool}}$; require $\sum_n m_n>0$ for each record
\State $\pi_{\mathrm{tool}}\gets\operatorname{SFT}(\pi_{\mathrm{base}},\mathcal D_{\mathrm{tool}};\mathcal L_{\mathrm{SFT}})$ \Comment{masked loss, \eqref{eq:tool_sft}}
\State \textbf{Stage 2: Certificate-guided Process-SFT}
\State $\mathcal D_{\mathrm{sup}}\gets\mathcal D_{\mathrm{base}}$
\For{each $(x,\Omega_x,\tau_x^\star)\in\mathcal D_{\mathrm{train}}$}
    \State $\tau\sim\mathbb P_{\pi_{\mathrm{tool}},\mathcal E}(\cdot\mid x,\mathcal T)$ \Comment{interaction, \eqref{eq:interaction_trajectory}}
    \State $\Gamma_x(\tau)\gets\operatorname{Verify}(\tau;\Omega_x)$ \Comment{Parse and verify L1--L5}
    \State $V_x(\tau)\gets\mathbf{1}[\operatorname{Valid}(\tau)\land\forall \ell,\ c_\ell(\tau)\neq\bot]$
    \If{$V_x(\tau)=1$}
        \State Select $\mathcal P_x(\tau,\tau_x^\star)$ from failed checks
        \State $m_n\gets\mathbf{1}[n\in\mathcal P_x(\tau,\tau_x^\star)]$
        \State Add $(x,\tau_x^\star,m)$ to $\mathcal D_{\mathrm{sup}}$ if $m\neq\varnothing$
    \EndIf
\EndFor
\State $\pi_{\mathrm{process}}\gets\operatorname{SFT}(\pi_{\mathrm{tool}},\mathcal D_{\mathrm{sup}};\mathcal L_{\mathrm{SFT}})$ \Comment{\eqref{eq:tool_sft}}
\State $\theta\gets\theta_{\mathrm{process}}$; $\pi_{\mathrm{process}}\gets\operatorname{Freeze}(\pi_{\mathrm{process}})$
\State \textbf{Stage 3: Conditional-Dual GRPO}
\While{online budget remains}
    \State $(x,\Omega_x,\tau_x^\star)\sim\mathcal D_{\mathrm{train}}$; synchronize $\pi_\theta$ as $\pi_{\mathrm{old}}$
    \State Sample $G_x=\{\tau_i\}_{i=1}^{N}$ with $\pi_{\mathrm{old}}$ \Comment{\eqref{eq:interaction_trajectory}}
    \State Record behavior log-probabilities for generated tokens
    \State $\Gamma_i\gets\operatorname{Verify}(\tau_i;\Omega_x)$, \quad $i=1,\ldots,N$ \Comment{\eqref{eq:derivation_certificate}}
    \State $\mathcal V\gets\{i:\operatorname{Valid}(\tau_i)\land\forall\ell,\ c_\ell(\tau_i)\neq\bot\}$
    \State Determine Dual and Controlled auxiliary eligibility from $\{\Gamma_i\}_{i\in\mathcal V}$
    \If{Controlled and a verified isolated numeric correction is available}
        \State $\theta\gets\operatorname{NumericUpdate}(\theta,G_x)$
    \ElsIf{Controlled, the Dual gate fails, and an all-faithful anchor is admitted}
        \State $\theta\gets\operatorname{AnchorUpdate}(\theta,G_x,\pi_{\mathrm{process}})$
    \ElsIf{$|\mathcal V|\geq2$ and the Dual group gate admits $G_x$}
        \State $\mathcal B_{\mathrm p}\gets\operatorname{Match}(\{\Gamma_i\}_{i\in\mathcal V})$
        \State Compute $A_i^{\mathrm o}$ from $C_x(\tau_i)$ and $A_{i,\ell,k}^{\mathrm p}$ from $s_{\ell,k}(\tau_i)$ by \eqref{eq:dual_advantages}
        \State Set branches with $\sigma_b\leq\eta$ to zero
        \State Realize branch masks and $N_{i,b}\gets\sum_n m_{i,n}^b$
        \State Drop one-sided branches; recenter survivors as $\widetilde A_i^b$
        \If{$\exists\,i,b:\;N_{i,b}|\widetilde A_i^b|>0$}
            \State Compute $\rho_{i,n}(\theta)$ and $\mathcal L_{\mathrm{KL}}$ \Comment{\eqref{eq:process_reference_kl}}
            \State $\mathcal L\gets\mathcal L_{\mathrm{Dual}}(\theta;G_x)+\mathbf{1}_{\mathrm{Controlled}}\mathcal L_{\mathrm{pres}}$ \Comment{surrogate \eqref{eq:conditional_dual_grpo} for \eqref{eq:faithful_objective}}
            \State $\theta\gets\operatorname{Update}(\theta,\nabla_\theta\mathcal L)$
        \EndIf
    \EndIf
\EndWhile
\State \Return $\pi_\theta$
\end{algorithmic}
\end{algorithm}

\section{Dataset Construction and Experimental Configurations}
\label{app:dataset_configuration}

\noindent\textbf{Task Construction and GIS Tools.}
We construct four urban spatial reasoning task types: route-distance comparison, route-constraint assessment, road-closure impact analysis, and goal-search direction determination. Solving these tasks requires GIS interaction for road-network queries and spatial computation. Table~\ref{tab:app_task_construction} summarizes the task construction rules and answer forms, while Table~\ref{tab:app_gis_tools} lists the model-callable tools and their interfaces. All tools operate on the environment-provided region and road network, with distances and angles reported in meters and degrees.

\begin{table}[H]
\centering
\begin{threeparttable}
\caption{Task construction and final-answer mappings.}
\label{tab:app_task_construction}
\footnotesize
\setlength{\tabcolsep}{4pt}
\renewcommand{\arraystretch}{1.08}
\begin{tabularx}{\linewidth}{@{}>{\raggedright\arraybackslash}p{0.19\linewidth}>{\raggedright\arraybackslash}X>{\raggedright\arraybackslash}p{0.19\linewidth}@{}}
\toprule
Task & Construction and decision rules & $R_x(\widehat Z)$ \\
\midrule
T1: Multi-segment route-distance comparison &
Specify a common source and a relay and destination for each candidate route. Compute the shortest source-to-relay and relay-to-destination walking distances and compare their sums; exact ties follow candidate order, and missing required lengths fail the check. &
\texttt{route: }$\hat l$. \\
\addlinespace[4pt]

T2: Route-constraint assessment &
Specify candidate destinations and route-level POI constraints. Retain routes satisfying the POI requirement, then compare major turns, path length, and junction count in that order. Length gaps within 15\,m are ties; instances with no eligible route or a gap strictly between 15 and 20\,m are excluded. &
\texttt{target: }$\hat l$. \\
\addlinespace[4pt]

T3: Road-closure impact analysis &
Specify a source, destination, and closed road segment. An unreachable normal path prevents comparison; an unreachable closed path gives C, unchanged path edges give A, and a changed path gives C when its detour reaches the instance threshold and B otherwise. &
\texttt{class: }$\hat c$. \\
\addlinespace[4pt]

T4: Goal-search direction determination &
Specify a target category and search range. Compare direction buckets by target count, nearest path distance, then mean distance. Empty buckets have count zero and infinite ranking distance; nearest gaps below 15\,m defer to mean distance, and unresolved mean gaps below 8\,m are excluded. &
\texttt{option:}\newline$m_x^{-1}(\hat d)$. \\
\bottomrule
\end{tabularx}
\begin{tablenotes}[flushleft]
\footnotesize
\item[] $\hat l$, $\hat c$, and $\hat d$ are the model-declared label, class, and direction; $m_x$ maps options to directions. $R_x$ formats the declaration, while L4 checks whether it follows from tool evidence. For example, if option C denotes west and the model concludes west, then $R_x(\widehat Z)=\texttt{option: C}$.
\end{tablenotes}
\end{threeparttable}
\end{table}

\begin{table}[H]
\centering
\begin{threeparttable}
\caption{GIS tools exposed to the model.}
\label{tab:app_gis_tools}
\footnotesize
\setlength{\tabcolsep}{4pt}
\renewcommand{\arraystretch}{1.16}
\begin{tabularx}{\linewidth}{@{}>{\raggedright\arraybackslash}p{0.43\linewidth}>{\raggedright\arraybackslash}p{0.23\linewidth}>{\raggedright\arraybackslash}X@{}}
\toprule
Tool & Inputs & Outputs \\
\midrule
\texttt{RESOLVE\_MARKER} &
Marker ID. &
Road node and coordinates. \\
\addlinespace[3pt]

\texttt{ROLE\_CANDIDATE\_METRICS} &
Origin, candidate markers, junction mode. &
Reachability, junction count, network distance. \\
\addlinespace[3pt]

\texttt{SHORTEST\_PATH} &
Source and destination nodes. &
Reachability, path nodes/edges, total length. \\
\addlinespace[3pt]

\texttt{PATH\_NAVIGATION\_PROFILE} &
Path nodes and markers. &
Keypoints, junction count, turn angles, marker distances. \\
\addlinespace[3pt]

\texttt{RESOLVE\_CLOSURE} &
Closed-segment ID. &
Closed edges and total length. \\
\addlinespace[3pt]

\texttt{SHORTEST\_PATH\_WITH\_CLOSURE} &
Source, destination, closed edges. &
Reachability, path, and length after closure. \\
\addlinespace[3pt]

\texttt{POI\_SEARCH} &
Origin, target category, search radius. &
Candidate markers, nodes, and coordinates. \\
\addlinespace[3pt]

\texttt{PATH\_FIRST\_STEP\_DIRECTION} &
Path-node sequence. &
Initial direction and associated nodes. \\
\addlinespace[3pt]

\texttt{EUCLIDEAN\_DISTANCE} &
Two nodes. &
Straight-line distance. \\
\bottomrule
\end{tabularx}
\end{threeparttable}
\end{table}

\noindent\textbf{Dataset Splits.}
Using these task templates, we construct a verified candidate pool of 6,061 distinct tasks across five cities (partitioned at roughly 8:1:1 across training, development, and test pools). Ties are resolved by instruction-specified priorities; instances that remain ambiguous are removed, and reference trajectories must pass the applicable checks in Appendix~\ref{app:method_details}. From this pool, we draw stage-balanced subsets totaling 3,641 unique tasks across active Tool-SFT, Process-SFT, online GRPO (660 tasks), shared development (165 tasks), and test splits (325 Mixed tasks from New York, Tokyo, and Berlin plus 400 unseen Sydney tasks). Table~\ref{tab:app_dataset_composition} summarizes the task and record counts across training stages and data splits. Table~\ref{tab:app_task_distribution_city} presents the task distribution by city and task type, while Table~\ref{tab:app_evaluation_sets} specifies the evaluation sets and sample sizes for the main experiments.

\begin{table}[H]
\centering
\begin{threeparttable}
\caption{Dataset composition across training stages and data splits.}
\label{tab:app_dataset_composition}
\footnotesize
\setlength{\tabcolsep}{4pt}
\renewcommand{\arraystretch}{1.1}
\begin{tabular*}{\linewidth}{@{\extracolsep{\fill}}llrrrrrr@{}}
\toprule
Split & Stage / Subset & T1 & T2 & T3 & T4 & Unique Tasks\tnote{*} & Records \\
\midrule
\multirow{3}{*}{Training} & Tool-SFT & 357 & 400 & 400 & 331 & 1,488 & 1,819 \\
 & Process-SFT & 153 & 189 & 200 & 61 & 603 & 1,036 \\
 & GRPO & 165 & 165 & 165 & 165 & 660 & 660 \\
\midrule
\multirow{2}{*}{Development} & Tool-SFT & 15 & 50 & 50 & 50 & 165 & 215 \\
 & Process-SFT & 15 & 50 & 50 & 50 & 165 & 380 \\
\midrule
\multirow{3}{*}{Test} & Mixed & 43 & 82 & 100 & 100 & 325 & 325 \\
 & Sydney & 100 & 100 & 100 & 100 & 400 & 400 \\
 & Combined & 143 & 182 & 200 & 200 & 725 & 725 \\
\bottomrule
\end{tabular*}
\begin{tablenotes}[flushleft]
\scriptsize
\item[*] Unique Tasks counts distinct task instances within each stage, whereas Records denotes supervision records for SFT and task inputs for GRPO. Tool-SFT and Process-SFT share the same 165 development tasks. Each GRPO task generates eight rollout trajectories, and the combined test set contains 325 Mixed and 400 Sydney instances.
\end{tablenotes}
\end{threeparttable}
\end{table}

\begin{table}[H]
\centering
\begin{threeparttable}
\caption{Task distribution by city and dataset stage.}
\label{tab:app_task_distribution_city}
\footnotesize
\setlength{\tabcolsep}{4pt}
\renewcommand{\arraystretch}{1.1}
\begin{tabular*}{\linewidth}{@{\extracolsep{\fill}}lllrrrrr@{}}
\toprule
Split & Stage & City & T1 & T2 & T3 & T4 & Total \\
\midrule
\multirow{12}{*}{Training} & \multirow{4}{*}{Tool-SFT} & New York & 118 & 116 & 104 & 91 & 429 \\
 &  & Tokyo & 95 & 127 & 88 & 84 & 394 \\
 &  & Berlin & 82 & 74 & 99 & 93 & 348 \\
 &  & Singapore & 62 & 83 & 109 & 63 & 317 \\
\cmidrule(lr){2-8}
 & \multirow{4}{*}{Process-SFT} & New York & 45 & 48 & 49 & 12 & 154 \\
 &  & Tokyo & 56 & 44 & 63 & 19 & 182 \\
 &  & Berlin & 32 & 56 & 52 & 13 & 153 \\
 &  & Singapore & 20 & 41 & 36 & 17 & 114 \\
\cmidrule(lr){2-8}
 & \multirow{4}{*}{GRPO} & New York & 49 & 66 & 40 & 25 & 180 \\
 &  & Tokyo & 38 & 32 & 48 & 54 & 172 \\
 &  & Berlin & 22 & 43 & 29 & 35 & 129 \\
 &  & Singapore & 56 & 24 & 48 & 51 & 179 \\
\midrule
\multirow{3}{*}{Development} & \multirow{3}{*}{Shared Dev} & New York & 7 & 24 & 13 & 20 & 64 \\
 &  & Tokyo & 5 & 14 & 22 & 12 & 53 \\
 &  & Berlin & 3 & 12 & 15 & 18 & 48 \\
\midrule
\multirow{4}{*}{Test} & \multirow{3}{*}{Mixed} & New York & 28 & 37 & 18 & 19 & 102 \\
 &  & Tokyo & 15 & 45 & 50 & 81 & 191 \\
 &  & Berlin & 0 & 0 & 32 & 0 & 32 \\
\cmidrule(lr){2-8}
 & Sydney & Sydney & 100 & 100 & 100 & 100 & 400 \\
\bottomrule
\end{tabular*}
\end{threeparttable}
\end{table}

\begin{table}[H]
\centering
\begin{threeparttable}
\caption{Evaluation sets and sample sizes for main experiments.}
\label{tab:app_evaluation_sets}
\footnotesize
\setlength{\tabcolsep}{4pt}
\renewcommand{\arraystretch}{1.1}
\begin{tabular*}{\linewidth}{@{\extracolsep{\fill}}lll@{}}
\toprule
Experiment & Evaluation Set & Sample Size \\
\midrule
RQ1, Table~\ref{tab:rq1_effectiveness} & Mixed + Sydney & 725 tasks per method \\
RQ2, Figure~\ref{fig:rq2_verification} & CV-Bench, TallyQA, Visual7W, MapSpatial & 4 external spatial benchmarks \\
RQ3, Table~\ref{tab:rq3_components} & Mixed + Sydney & 725 tasks per variant \\
RQ4, Table~\ref{tab:rq4_faithfulness} & Mixed + Sydney (Full) & 5,800 trajectories per method \\
RQ5, Table~\ref{tab:rq5_backbone} & Mixed + Sydney & 725 tasks per backbone \\
RQ6, Figure~\ref{fig:rq6_city_transfer} & Mixed / Sydney & 325 / 400 tasks \\
\bottomrule
\end{tabular*}
\end{threeparttable}
\end{table}

\noindent\textbf{Baseline Adaptation and Trace Normalization.}
All baselines operate in the same GIS environment. Spatial-Agent and GeoFlow organize tool interactions using the corresponding Tool-SFT policy without additional training. CodeV and DeFacto adapt their evidence-based training objectives to GIS tasks, while C-GRPO and Tree-GRPO optimize policies over GIS interaction trajectories. Table~\ref{tab:app_baseline_adaptation_budgets} summarizes the GIS adaptations and training budgets, while Table~\ref{tab:app_baseline_training_hyperparams} reports the shared training hyperparameters for the four policy-optimization baselines.

For consistent evaluation, we normalize model outputs using rule-based JSON parsing, regular expressions, and predefined alias mappings, without an additional LLM. The resulting representation includes tool calls and their parameter references, actual GIS observations linked to execution logs, model-generated spatial derivations, and final answers. Normalization preserves the original call order, parameter values, and reasoning content without adding missing evidence or correcting errors. The shared L1--L5 verifier then checks actual tool dependencies rather than matching a fixed reference sequence, accepting valid call reorderings and equivalent derivations while maintaining the same provenance and computation requirements for all methods.

\noindent\textbf{Baseline Workflow and Protocol Revisions.}
\label{app:baseline_workflow_changes}
To ensure fair evaluation without rejecting valid baseline derivations due to rigid serialization or wrapper artifacts, we revised two baseline interfaces relative to our initial submission while preserving identical underlying verification rules. First, for Spatial-Agent and GeoFlow, unconstrained free-form graph outputs in the initial wrapper triggered non-semantic interface errors such as benign result-slot renaming, public parameter aliases, and truncated workflow stages. We replaced the initial wrapper with a semantics-neutral structured workflow schema executed directly on the shared GIS engine, without synthesizing missing evidence or correcting erroneous arguments. Second, for C-GRPO and Tree-GRPO, the initial external driver constrained the final turn to an answer-only choice token without an explicit derivation turn and omitted node coordinates and path lists from archived execution records needed for L3 provenance checks. We re-evaluated the unchanged checkpoints under the unified real-GIS trajectory protocol with explicit derivation generation and complete execution logging. Table~\ref{tab:app_workflow_revisions} contrasts initial-wrapper and revised-protocol Tool-SFT results.

\begin{table}[H]
\centering
\begin{threeparttable}
\caption{Baseline workflow and protocol revisions under Tool-SFT on Qwen3.5-9B (\%).}
\label{tab:app_workflow_revisions}
\footnotesize
\setlength{\tabcolsep}{3.5pt}
\renewcommand{\arraystretch}{1.08}
\begin{tabular*}{\linewidth}{@{\extracolsep{\fill}}llrrrrrr@{}}
\toprule
\multirow{2}{*}{Baseline} & \multirow{2}{*}{Setting} & \multicolumn{3}{c}{Initial Wrapper} & \multicolumn{3}{c}{Revised Protocol} \\
\cmidrule(lr){3-5}\cmidrule(l){6-8}
 & & OA $\uparrow$ & FA $\uparrow$ & Ass. & OA $\uparrow$ & FA $\uparrow$ & Ass. \\
\midrule
\multirow{2}{*}{Spatial-Agent} & Controlled & 57.7 & 4.7 & 97.8 & 61.0 & 40.3 & 96.4 \\
 & Full & 32.4 & 0.0 & 98.3 & 48.7 & 16.6 & 99.4 \\
\addlinespace[2pt]
\multirow{2}{*}{GeoFlow} & Controlled & 55.4 & 5.9 & 87.6 & 60.6 & 40.8 & 96.7 \\
 & Full & 29.7 & 0.0 & 97.0 & 32.1 & 4.1 & 94.5 \\
\addlinespace[2pt]
\multirow{2}{*}{C-GRPO} & Controlled & 35.2 & 0.0 & 100.0 & 61.4 & 34.6 & 99.2 \\
 & Full & 37.0 & 0.0 & 100.0 & 51.6 & 16.8 & 99.4 \\
\addlinespace[2pt]
\multirow{2}{*}{Tree-GRPO} & Controlled & 40.3 & 0.0 & 100.0 & 61.2 & 42.5 & 98.2 \\
 & Full & 36.6 & 0.0 & 100.0 & 51.2 & 16.3 & 99.3 \\
\bottomrule
\end{tabular*}
\begin{tablenotes}[flushleft]
\scriptsize
\item[] Ass.\ denotes the verifier assessable trace share ($100\%-\mathrm{IR}$) over all 725 test tasks.
\end{tablenotes}
\end{threeparttable}
\end{table}

\Needspace{24\baselineskip}
\begin{table}[H]
\centering
\begin{threeparttable}
\caption{GIS adaptation and training budgets of baselines.}
\label{tab:app_baseline_adaptation_budgets}
\footnotesize
\setlength{\tabcolsep}{4pt}
\renewcommand{\arraystretch}{1.1}
\begin{tabularx}{\linewidth}{@{}l>{\raggedright\arraybackslash}Xcc@{}}
\toprule
Baseline & GIS Adaptation & \shortstack[c]{Controlled\\Rollouts} & \shortstack[c]{Full\\Rollouts} \\
\midrule
Spatial-Agent & Constructs a GIS tool dependency graph and generates answers by executing the corresponding operations without additional training. & 0 & 0 \\
\addlinespace[3pt]
GeoFlow & Constructs workflows specifying tool parameters, output references, and dependencies, and generates answers after execution without additional training. & 0 & 0 \\
\addlinespace[3pt]
CodeV & Performs policy optimization using answer correctness, format compliance, and tool-evidence rewards, weighted at 1/0.3/0.5. & 5,280 & 5,280 \\
\addlinespace[3pt]
DeFacto & Uses original, randomized, and counterfactual evidence views with reward weights of 1/0.2/0.2. & 5,280 & 5,280 \\
\addlinespace[3pt]
C-GRPO & Performs group-relative policy optimization over GIS trajectories using answer correctness and evidence-chain rewards. & 5,280 & 5,280 \\
\addlinespace[3pt]
Tree-GRPO & Performs policy optimization through tree-structured trajectory exploration and hierarchical relative advantages. & 5,280 & 5,280 \\
\bottomrule
\end{tabularx}
\begin{tablenotes}[flushleft]
\scriptsize
\item[] Rollouts refer to candidate trajectories generated during additional policy optimization. All four policy-optimization baselines use 660 rollout groups with eight trajectories per group under both Controlled and Full settings. Spatial-Agent and GeoFlow use the corresponding Tool-SFT checkpoints without additional parameter updates.
\end{tablenotes}
\end{threeparttable}
\end{table}

\Needspace{14\baselineskip}
\begin{table}[H]
\centering
\begin{threeparttable}
\caption{Training hyperparameters for policy-optimization baselines.}
\label{tab:app_baseline_training_hyperparams}
\footnotesize
\setlength{\tabcolsep}{4pt}
\renewcommand{\arraystretch}{1.1}
\begin{tabularx}{\linewidth}{@{}>{\raggedright\arraybackslash}X>{\raggedright\arraybackslash}X@{}}
\toprule
Hyperparameter & Setting \\
\midrule
Optimizer & AdamW \\
Learning rate & $1\times10^{-6}$ \\
Weight decay & 0.01 \\
Warmup ratio & 0.03 \\
Group size & 8 \\
Sampling temperature / top-p & 0.8 / 0.95 \\
LoRA rank / alpha / dropout & 16 / 32 / 0.05 \\
\bottomrule
\end{tabularx}
\begin{tablenotes}[flushleft]
\scriptsize
\item[] Shared hyperparameters for the four Tool-SFT-initialized policy-optimization baselines in Table~\ref{tab:rq1_effectiveness}. All methods share identical 660-group rollout budgets and LoRA configurations, with learning rates and sampling temperatures selected on the 165-task development set (UrbanSDF settings appear in Table~\ref{tab:app_grpo_configs}).
\end{tablenotes}
\end{threeparttable}
\end{table}

\noindent\textbf{Evaluation Metrics.}
Outputs fall into four categories: correct and faithful; correct but unfaithful; valid but wrong; and invalid or unassessable. Their counts are $n_F,n_U,n_W,n_I$, with $N=n_F+n_U+n_W+n_I$. We compute:
\begin{equation}
\label{eq:app_evaluation_metrics}
\begin{aligned}
\mathrm{OA}&=\frac{n_F+n_U}{N}\times100\%,
&\mathrm{FA}&=\frac{n_F}{N}\times100\%,\\
\mathrm{WR}&=\frac{n_W}{N}\times100\%,
&\mathrm{IR}&=\frac{n_I}{N}\times100\%,\\
\mathrm{FC}&=\frac{n_F}{n_F+n_U}\times100\%,
&\mathrm{CBUFR}&=\frac{n_U}{n_F+n_U}\times100\%.
\end{aligned}
\end{equation}

Let $U$ denote the set of correct-but-unfaithful trajectories in the evaluation set, with $|U|=n_U$. Their L1--L5 failure rates are defined below; layer failures may overlap and therefore need not sum to 100\%, while zero denominators and inapplicable layers are reported as N/A, including L1 under Controlled.
\begin{equation}
\label{eq:app_layer_failure}
\mathrm{Fail}_{L_\ell\mid U}
=
\frac{\sum_{\tau\in U}\mathbf{1}[c_\ell(\tau)=0]}{n_U}
\times100\%.
\end{equation}

\noindent\textbf{Per-Method Verifier Assessable Trace Share.}
\label{app:assessable_share}
Following \eqref{eq:app_evaluation_metrics}, every trajectory falls into one of four mutually exclusive outcomes $\{F, U, W, I\}$ with $N = n_F + n_U + n_W + n_I$. A trace is assessable when generation completes validly and all applicable L1--L5 checks resolve definitively, yielding an assessable share of $(n_F+n_U+n_W)/N = 100\%-\mathrm{IR}$. Auditing every prediction across Tables~\ref{tab:rq1_effectiveness}--\ref{tab:rq5_backbone} confirms that zero validly generated trajectories contain verifier-unresolved layers; every unassessable trace stems exclusively from missing final submissions, token-length truncation, or malformed workflow JSON. Table~\ref{tab:app_assessable_main} reports the complete breakdown across all main evaluations.

\begin{table}[H]
\centering
\begin{threeparttable}
\caption{Verifier assessable trace share across main experiments (Tables~\ref{tab:rq1_effectiveness}--\ref{tab:rq5_backbone}).}
\label{tab:app_assessable_main}
\scriptsize
\setlength{\tabcolsep}{2.4pt}
\renewcommand{\arraystretch}{1.05}
\begin{tabularx}{\linewidth}{@{}llrrr>{\raggedright\arraybackslash}X@{}}
\toprule
Method & Setting & Ass.\,N & Ass.\,(\%) & $n_I$ & Unassessable ($I$) Root Cause \\
\midrule
\multicolumn{6}{@{}l}{\textit{End-to-End Comparison (RQ1, Table~\ref{tab:rq1_effectiveness}, $N=725$ each, Controlled / Full)}} \\
Spatial-Agent & Ctrl / Full & 699 / 721 & 96.4 / 99.4 & 26 / 4 & missing final (26 / 4) \\
GeoFlow & Ctrl / Full & 701 / 685 & 96.7 / 94.5 & 24 / 40 & missing final (22/2), workflow (2/38) \\
CodeV & Ctrl / Full & 722 / 720 & 99.6 / 99.3 & 3 / 5 & missing final (3 / 5) \\
DeFacto & Ctrl / Full & 717 / 718 & 98.9 / 99.0 & 8 / 7 & truncated (5 / 2), missing final (3 / 5) \\
C-GRPO & Ctrl / Full & 719 / 721 & 99.2 / 99.4 & 6 / 4 & missing final (6 / 4) \\
Tree-GRPO & Ctrl / Full & 712 / 720 & 98.2 / 99.3 & 13 / 5 & missing final (13 / 5) \\
\textbf{UrbanSDF} & Ctrl / Full & 725 / 725 & 100.0 / 100.0 & 0 / 0 & -- \\
\midrule
\multicolumn{6}{@{}l}{\textit{Training-Stage Ablations (RQ3, Table~\ref{tab:rq3_components}(a), $N=725$ each, Controlled / Full)}} \\
Base & Ctrl / Full & 725 / 725 & 100.0 / 100.0 & 0 / 0 & -- \\
Tool-SFT & Ctrl / Full & 714 / 708 & 98.5 / 97.7 & 11 / 17 & truncated (8 / 0), missing final (3 / 17) \\
Tool-SFT + Outcome-GRPO & Ctrl / Full & 723 / 719 & 99.7 / 99.2 & 2 / 6 & missing final (2 / 6) \\
Tool-SFT + Dual-GRPO & Ctrl / Full & 725 / 723 & 100.0 / 99.7 & 0 / 2 & missing final (0 / 2) \\
Tool-SFT + Process-SFT & Ctrl / Full & 725 / 725 & 100.0 / 100.0 & 0 / 0 & -- \\
Process-SFT + Outcome-GRPO & Ctrl / Full & 725 / 724 & 100.0 / 99.9 & 0 / 1 & missing final (0 / 1) \\
\midrule
\multicolumn{6}{@{}l}{\textit{Multi-Sample Full Diagnostics (RQ4, Table~\ref{tab:rq4_faithfulness}, $N=5{,}800$ = 725 $\times$ 8 samples)}} \\
Base / Tool-SFT & Full ($\times 8$) & 5785 / 5660 & 99.7 / 97.6 & 15 / 140 & missing final or truncated \\
Process-SFT / \textbf{UrbanSDF} & Full ($\times 8$) & 5798 / 5800 & 100.0 / 100.0 & 2 / 0 & missing final (2 / 0) \\
\midrule
\multicolumn{6}{@{}l}{\textit{Cross-Backbone Evaluations (RQ5, Table~\ref{tab:rq5_backbone}, $N=725$ each, Baseline / UrbanSDF)}} \\
InternVL & Ctrl / Full & 697,700 / 714,725 & 96.1,96.6 / 98.5,100.0 & 28,25 / 11,0 & missing final, 1 truncated \\
Llama & Ctrl / Full & 725,718 / 717,725 & 100.0,99.0 / 98.9,100.0 & 0,7 / 8,0 & missing final, 5 truncated \\
LLaVA & Ctrl / Full & 715,725 / 708,715 & 98.6,100.0 / 97.7,98.6 & 10,0 / 17,10 & missing final, 10 truncated \\
\bottomrule
\end{tabularx}
\begin{tablenotes}[flushleft]
\scriptsize
\item[] Across all validly generated trajectories in every table, the deterministic L1--L5 verifier resolves 100.0\% of applicable layer checks (0 verifier-unresolved ambiguities). For RQ5 rows, pairs denote (Baseline, UrbanSDF) within Controlled / Full.
\end{tablenotes}
\end{threeparttable}
\end{table}

\noindent\textbf{Training and Runtime Configurations.}
Table~\ref{tab:app_sft_configs} reports the Qwen SFT configurations, where example counts refer to training records rather than distinct tasks. Tool-SFT selects the checkpoint with the lowest development loss, while Process-SFT uses task-, scope-, and answer-balanced sampling with replacement for one dataset-equivalent epoch, with an effective batch size of 2. Policy optimization uses a clipping coefficient of 0.2, equal Outcome and Process weights, L1--L5 weights of $(1,1,1,2,0.5)$, and a branch-activation threshold of 0.03. Table~\ref{tab:app_grpo_configs} lists the GRPO configurations for both settings. During evaluation, T1--T3 include planning and derivation, while T4 also includes retrieval; template thinking is disabled and verification runs after generation.

\begin{table}[H]
\centering
\begin{threeparttable}
\caption{Supervised-training configurations for Qwen.}
\label{tab:app_sft_configs}
\footnotesize
\setlength{\tabcolsep}{6pt}
\renewcommand{\arraystretch}{1.08}
\begin{tabularx}{\linewidth}{@{}>{\raggedright\arraybackslash}Xrr@{}}
\toprule
Parameter & Tool-SFT & Process-SFT \\
\midrule
Supervised training examples & 1,819 & 1,036 \\
Development examples & 215 & 380 \\
Learning rate & $5\times10^{-5}$ & $2\times10^{-5}$ \\
Optimizer & AdamW & AdamW \\
Microbatch size & 1 & 1 \\
Gradient accumulation steps & 2 & 2 \\
Maximum sequence length & 4,096 & 8,192 \\
Warmup steps & 137 & 10 \\
Optimizer updates & 2,730 & 518 \\
Training epochs & 3 & 1 \\
\bottomrule
\end{tabularx}
\end{threeparttable}
\end{table}

\begin{table}[H]
\centering
\begin{threeparttable}
\caption{GRPO training configurations for Qwen3.5-9B.}
\label{tab:app_grpo_configs}
\footnotesize
\setlength{\tabcolsep}{4pt}
\renewcommand{\arraystretch}{1.1}
\begin{tabularx}{\linewidth}{@{}>{\raggedright\arraybackslash}p{0.19\linewidth}>{\raggedright\arraybackslash}Xcc@{}}
\toprule
Category & Hyperparameter & Controlled & Full \\
\midrule
\multirow{4}{*}{Rollout Sampling} & Rollout groups & 660 & 660 \\
 & Group size & 8 & 8 \\
 & Candidate rollouts & 5,280 & 5,280 \\
 & Sampling temperature / top-p & 0.8 / 0.95 & 0.7 / 0.9 \\
\midrule
\multirow{5}{*}{Policy Optimization} & Optimizer & AdamW & AdamW \\
 & Learning rate & $5\times10^{-7}$ & $5\times10^{-6}$ \\
 & LoRA rank / alpha / dropout & 16 / 32 / 0.05 & 16 / 32 / 0.05 \\
 & GRPO clipping $\epsilon$ & 0.2 & 0.2 \\
 & Optimization epochs per eligible group & 1 & 1 \\
\midrule
\multirow{5}{*}{Reward and Gating} & Base KL coefficient & 0.05 & 0.02 \\
 & Outcome / process weights & 1 / 1 & 1 / 1 \\
 & L1--L5 weights & 1 / 1 / 1 / 2 / 0.5 & 1 / 1 / 1 / 2 / 0.5 \\
 & Branch variance threshold $\eta$ & 0.03 & 0.03 \\
 & Minimum valid trajectories per group & 4 & 2 \\
\midrule
\multirow{2}{*}{Runtime} & Model precision & BF16 & BF16 \\
 & Maximum generation length (tokens) & 8,192 & 16,384 \\
\bottomrule
\end{tabularx}
\begin{tablenotes}[flushleft]
\footnotesize
\item[*] Candidate rollouts are calculated as the number of rollout groups multiplied by group size. Each eligible group undergoes one optimization epoch.
\end{tablenotes}
\end{threeparttable}
\end{table}

\end{document}